%% file: main.tex
\documentclass[sigconf,10pt,nonacm]{acmart}

\input{tex/preamble}
\graphicspath{{assets/}}

\title[\sysname{}: Continuous Dynamic Anchoring for Mobile Augmented Reality]{\sysname{}: Continuous Dynamic Anchoring for \\ Mobile Augmented Reality}

\input{tex/authors}

\begin{document}
\raggedbottom

\input{tex/abstract}
\maketitle

\input{tex/introduction}
\input{tex/problem_overview}
\input{tex/methodology}
\input{tex/system_design}

\input{tex/implementation}

\input{tex/evaluation}

\input{tex/related}
\input{tex/conclusion}
\input{tex/acknowledgments}

\balance
\bibliographystyle{ACM-Reference-Format}
\bibliography{references}

\clearpage
\appendix

\end{document}

%% file: tex/preamble.tex
\usepackage{booktabs}
\usepackage{array}
\usepackage{tabularx}
\usepackage{algorithm}
\usepackage{algpseudocode}
\usepackage{amsmath}

\usepackage{amssymb}
\usepackage{float}
\usepackage{xcolor}
\usepackage[normalem]{ulem}
\usepackage{microtype}
\usepackage[inkscapelatex=false]{svg}
\usepackage{enumitem}
\usepackage{makecell}
\usepackage{multirow}
\usepackage{xspace}
\usepackage[normalem]{ulem}
\usepackage{cleveref}
\usepackage{balance}

\usepackage{caption}
\usepackage[labelformat = parens, labelsep = space, textfont=small]{subcaption}

\newcommand{\emul}[1]{\emph{\uline{#1}}}

\renewcommand{\arraystretch}{1.12}
\definecolor{pro_green}{rgb}{0.0, 0.66, 0.47}
\definecolor{overleaf_green}{rgb}{0.08, 0.54, 0.02}
\newcommand{\sysname}{\textsc{RivetAR}\xspace}

\newcommand{\para }[1]{\noindent  {\bf #1}}

\definecolor{captionpurple}{RGB}{112,48,160}
\DeclareCaptionFont{captionpurple}{\color{captionpurple}}
\makeatletter
\@ACM@balancefalse
\makeatother

\AddToHook{cmd/maketitle/before}{%
  \hypersetup{urlcolor=black}%
}

\AtEndPreamble{%
  \hypersetup{
    colorlinks=true,
    allcolors=magenta
  }%
}

%% file: tex/authors.tex
\author{Zhanhong Huang}
\email{zhuang5@wpi.edu}
\orcid{0009-0004-6761-1145}
\affiliation{%
  \institution{Worcester Polytechnic Institute}
  \city{Worcester}
  \state{MA}
  \country{USA}
}

\author{Yiqin Zhao}
\email{yzigm@rit.edu}
\orcid{0000-0003-1044-4732}
\affiliation{%
  \institution{Rochester Institute of Technology}
  \city{Rochester}
  \state{NY}
  \country{USA}
}

\author{Tian Guo}
\email{tian@wpi.edu}
\orcid{0000-0003-0060-2266}
\affiliation{%
  \institution{Worcester Polytechnic Institute}
  \city{Worcester}
  \state{MA}
  \country{USA}
}

\renewcommand{\shortauthors}{Huang et al.}

%% file: tex/abstract.tex
\begin{abstract}
Mobile augmented reality needs accurate, timely object poses
to keep virtual content attached to moving objects.
For depth-assisted tracking, generating depth for every frame can
exceed mobile compute budgets, while waiting for offloaded inferences delays pose updates.
We present \sysname, a client-edge system for continuous dynamic
anchoring through prior-free object tracking.
The \sysname client reuses 3D points reconstructed from earlier depth to estimate current poses, while the edge renews reference geometry and corrects pose estimates.
We further design tracking-guided cropping and task coordination
to reduce the cost and delay of reference updates.
Qualitative results from two recorded sequences show that
\sysname keeps virtual content aligned with a LEGO vehicle
during rotation and translation.
In controlled simulations of 30 synthetic sequences with depth
generation included, \sysname reduces mean pose latency by
85.4\% and query-time translation RMSE by 61.0\% compared with FoundationPose, which uses a CAD model as a prior.
\end{abstract}

%% file: tex/introduction.tex
\section{Introduction}
\label{sec:introduction}

\input{tex/figures/ar_assembly_teaser}

Mobile augmented reality (AR) overlays virtual instructions and
annotations on physical objects for applications such as assembly
guidance~\cite{tang2003assembly}, remote
assistance~\cite{gauglitz2014collaboration}, and
education~\cite{kaufmann2003education}.
In an assembly task, for example, an annotation should follow a
component as the user moves it into place
(Figure~\ref{fig:ar-assembly-teaser}).
\emph{Dynamic anchoring} maintains this attachment by updating the object's
six-degree-of-freedom (6DoF) pose, which describes its position and
orientation relative to the camera~\cite{xu2021followupar}.
However, even an accurate pose can leave the overlay misaligned if the physical object has moved before the pose update completes.
Supporting these interactions therefore calls for accurate, timely pose
updates within the sensing and computing constraints of mobile devices.

Existing object trackers that combine RGB images with depth offer
a useful starting point for mobile dynamic
anchoring~\cite{wen2023bundlesdf,wen2024foundationpose,lin2026point2pose}.
For headsets and other mobile devices equipped with stereo cameras,
stereo depth inference can provide the required depth even without
a dedicated depth
sensor~\cite{wen2025foundationstereo,wen2025fastfoundationstereo}.
However, running depth inference for every tracked frame can require more
computation than the mobile device can sustain. A natural approach is to offload such computation to an edge server~\cite{zhao2021xihe,kong2024arise}, but then the required depth is subject to variation in communication and remote
processing delays.

Fortunately, depth inference and pose estimation do not need to
run at the same frequency.
For a rigid object, 3D points reconstructed from an earlier depth
map can support pose estimation in subsequent RGB images.
Huang et al. follow this principle by reconstructing points at
keyframes and reusing them for later
tracking~\cite{huang2026dynamicanchor}.
This allows the client to follow object motion between potentially expensive depth updates.
However, as the object turns, previously observed surfaces can
move out of view, reducing the points available for tracking.
New depth can supply points on newly visible surfaces. Placing these new points in the object's coordinate frame is non-trivial because it relies on the estimated object pose at the time of capture.
An error in that pose can misplace the new points and affect
subsequent pose estimates, even when the depth itself is accurate.

To address the above-mentioned challenges, we present \sysname,
a collaborative client-edge system design that pairs depth reconstruction
with pose correction to renew tracking geometry
while sustaining local pose estimation
(Figure~\ref{fig:tracking-overview}).
The client's fast loop estimates the object's current pose from
RGB images and stored 3D points.
In parallel, the edge's slow loop reconstructs new points from
selected stereo observations and corrects the object pose
associated with each observation using an object map built
during tracking.
The client uses the corrected pose to place the new points in
the same object coordinate frame as its existing points.
It continues tracking with the existing points while preparing
the update, and adopts the new points only after confirming
that they support pose estimation in the current image.

To keep these geometry updates useful as the view changes,
\sysname reduces their cost and delay through tracking-guided
cropping and task coordination.
Cropping focuses client feature extraction and edge depth
inference on the tracked object, reducing computation and
the image data transmitted.
When depth inference is busy, the system keeps only the newest
waiting stereo observation, preventing older requests from
accumulating in a queue.
The edge also returns reconstructed 3D points as soon as they
are available, allowing the client to prepare the points and
their visual descriptors while the edge completes pose correction.
Overlapping these steps reduces the delay before the new points
can be used for tracking.

We implement \sysname and qualitatively evaluate it
on two recorded stereo sequences of a LEGO vehicle,
showing virtual content following its rotation
and translation.
For quantitative comparisons, we evaluate 30 synthetic
sequences through controlled simulations calibrated with
measured component runtimes.
With online stereo depth generation, \sysname achieves a
mean pose latency of 44.92\,ms and a query-time translation RMSE of
11.32\,mm, with pose errors measured using the latest
available estimate at each camera timestamp.
These results correspond to reductions of 85.4\% in pose
latency and 61.0\% in query-time translation RMSE relative to
FoundationPose~\cite{wen2024foundationpose} under the same
end-to-end tracking conditions.
\sysname also produces a new pose estimate for 88.7\%
of noninitial input frames.

Our main contributions are as follows\footnote{
We will open-source the relevant artifacts of \sysname upon publication.}:
\begin{itemize}[leftmargin=*,itemsep=2pt,topsep=3pt]
  \item We design a depth-assisted continuous tracking
  approach for prior-free dynamic anchoring, combining
  local pose estimation from stored 3D points with
  reference depth updates and proactive pose correction
  (\S\ref{sec:depth-assisted-continuous-tracking}).

  \item We develop client-edge collaborative tracking
  optimizations through tracking-guided cropping and
  tracking task coordination, reducing update costs,
  keeping waiting observations recent, and overlapping
  client reference preparation with edge pose correction
  (\S\ref{sec:collaborative-tracking}).

  \item We implement \sysname and demonstrate its
  competitive performance through qualitative real-world
  recordings and controlled quantitative benchmarks
  (\S\ref{sec:evaluation}).
\end{itemize}

%% file: tex/figures/ar_assembly_teaser.tex
\begin{figure}[t]
  \centering
  \captionsetup{font+={color=black}}
  \includegraphics[width=\columnwidth]{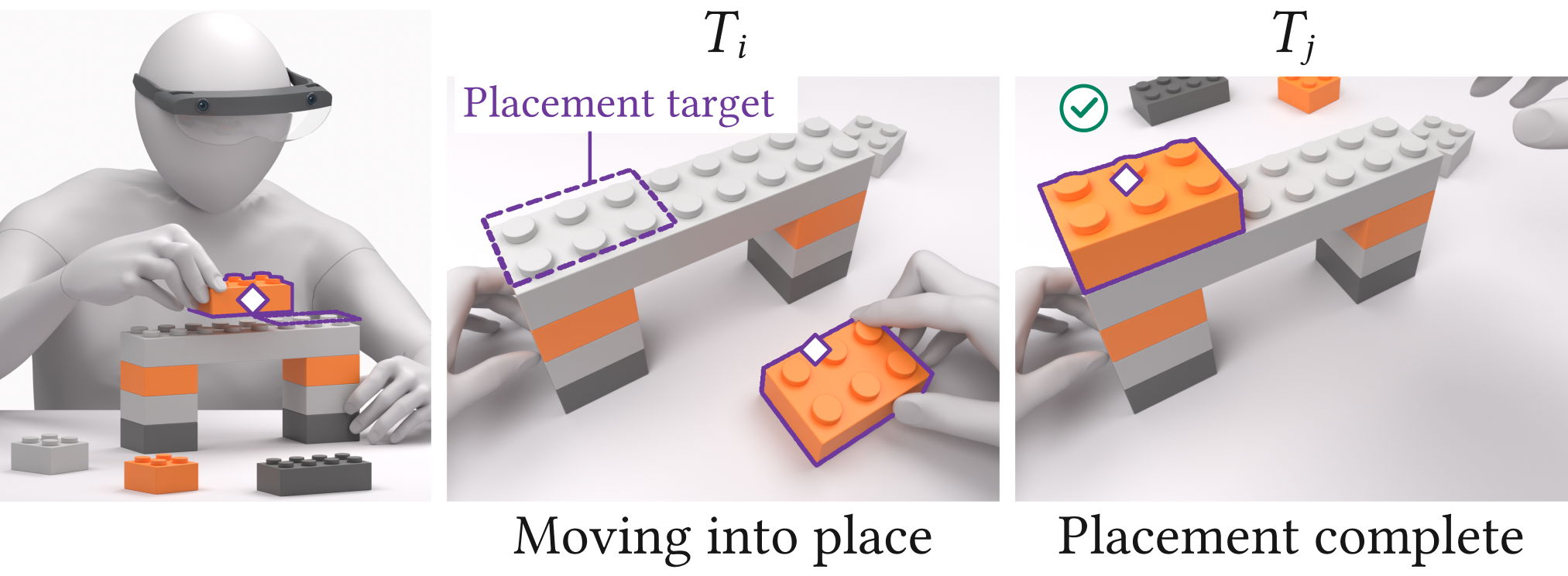}
  \caption{
  Dynamic anchoring keeps AR guidance attached to moving physical objects. 
  \textnormal{In this illustrative assembly example, the diamond marker and solid outline follow the orange block from $T_i$ to $T_j$.
    The dashed outline marks the fixed placement target
    on the bridge, and the green check indicates
    completed placement.}
  }
  \label{fig:ar-assembly-teaser}
\end{figure}

%% file: tex/problem_overview.tex
\section{Problem and Solution Overview}
\label{sec:problem-overview}

\input{tex/figures/tracking_overview}

Mobile AR frameworks use camera motion tracking to keep
virtual content aligned with locations in the physical
environment~\cite{google2023arcore}.
When a physical object moves independently, maintaining
the attachment of virtual content also requires tracking
the object's pose.
FollowUpAR~\cite{xu2021followupar} demonstrates such
follow-up effects by combining monocular visual features
with sparse mmWave radar measurements to estimate object
6DoF poses.
We focus on \emph{dynamic anchoring of rigid objects
using stereo RGB cameras}, with inferred depth
providing the tracking geometry.
The problem is to sustain accurate, timely pose updates
on the client while renewing the tracking geometry as
the object's visible surfaces change.
This must be achieved within mobile compute limits and
despite delays in obtaining depth from the edge.

\para{Key Challenges.}
Supporting dynamic anchoring under these constraints
presents three challenges.
First, applications need \emul{prior-free tracking}.
Physical objects vary in appearance and shape, and may have no prebuilt 3D model.
The system must therefore construct its reference
geometry from observations during tracking.
Second, interactive AR requires \emul{low-latency}
pose updates.
Even an accurate estimate can leave virtual content
visibly misaligned if the object moves before the
update becomes available.
Running depth inference for every frame can exceed
mobile compute budgets, while waiting for offloaded
results delays pose updates.
The client therefore needs to estimate poses between
depth updates.
Third, dynamic anchoring requires
\emul{robust tracking under object motion}.
As the object rotates, previously visible features
may disappear, so tracking needs points on newly
visible surfaces.
Placing these points in object coordinates depends on
the object's estimated pose in their source image.
Errors in this pose can misplace the points and affect
later tracking, even with accurate depth.
The system must therefore renew reference geometry
consistently as the view changes.

\para{Solution Overview.}
We use two connected loops to sustain pose updates
during \emph{slow stereo depth inference}.
The \emph{fast loop} reuses a client reference of
3D tracking feature points reconstructed from earlier
depth maps and stored in object coordinates with
visual descriptors.
It matches current RGB features to this reference
to estimate poses between depth updates
(\S\ref{sec:tracking-reconstruction}).
The edge's \emph{slow loop} infers depth from selected
stereo observations to reconstruct new points and
corrects source poses using an object map built
during tracking
(\S\ref{sec:tracking-state-management}).
The client uses the corrected source pose to place
new points in object coordinates.
It continues tracking with its existing reference and
adopts a candidate reference only after it supports
a valid pose estimate in a current image.
\sysname reduces update costs with tracking-guided cropping
and coordinates tasks to keep observations recent and
overlap reference preparation with pose correction
(\S\ref{sec:collaborative-tracking}).

%% file: tex/figures/tracking_overview.tex
\begin{figure*}[t]
\centering
\captionsetup{font+={color=black}}
\includegraphics[width=\textwidth]{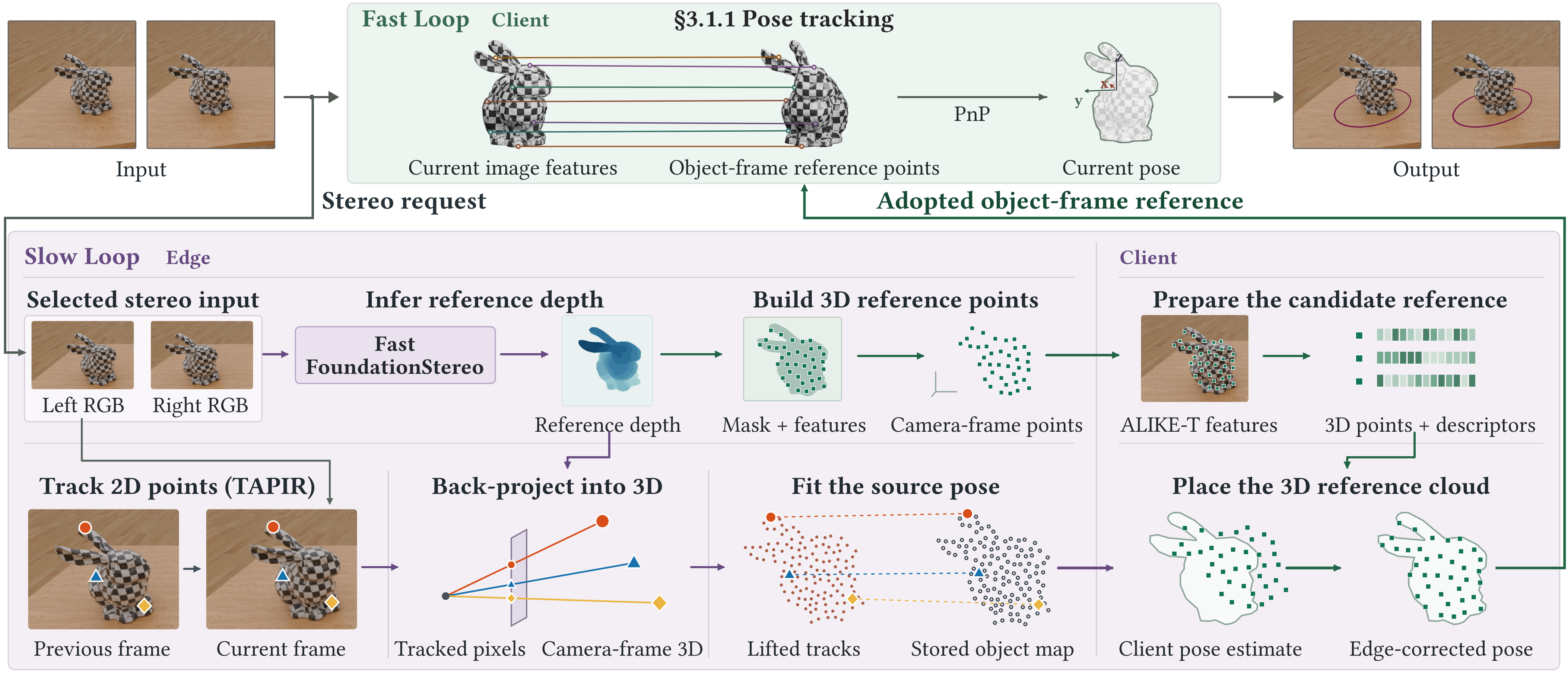}
\vspace{-1.5em}
\caption{\sysname tracks the object motion while the edge and client collaboratively update its 3D reference. \textnormal{The client fast loop estimates current poses by matching image features to stored 3D reference points. In the slow loop, the edge uses stereo depth to reconstruct new reference points and back-project tracked pixels into 3D. It aligns these tracked points with its object map to correct
the source pose. The client uses this pose to place the new points in object coordinates and validates the candidate reference against a
current image before adoption.}}
\label{fig:tracking-overview}
\end{figure*}

%% file: tex/methodology.tex
\section{Depth-Assisted Continuous Tracking}
\label{sec:depth-assisted-continuous-tracking}

Inspired by prior-free tracking systems~\cite{wen2023bundlesdf,
lin2026point2pose,huang2026dynamicanchor}, \sysname reconstructs 3D 
feature points from stereo observations and tracks them over time 
to estimate the object's pose.
We assume target masks are available for the selected
stereo observations used to reconstruct new tracking
points.
To mitigate the latency of stereo depth model inference, \sysname organizes its tracking into two connected loops, as shown in Figure~\ref{fig:tracking-overview}. The \emul{fast loop} (\S\ref{sec:tracking-reconstruction}) matches current image visual features to the tracking feature points in the client reference. It uses the matched image locations and their associated 3D points to estimate the object's current pose. As the view changes, the \emul{slow loop} (\S\ref{sec:tracking-state-management}) infers depth from selected stereo observations to reconstruct new points. It also corrects the object's pose for each selected observation. 

\subsection{Tracking with Reference Depth}
\label{sec:tracking-reconstruction}
\label{sec:continuous-tracking}

Interactive AR requires high-frame-rate tracking updates, leaving little time to estimate high-quality depth for each frame. To meet this runtime constraint, we reuse 3D tracking
feature points reconstructed from \emph{reference depth},
the depth maps inferred from earlier stereo images.
For a rigid object, these points remain fixed in object
coordinates as the object moves.
The \sysname client matches their visual descriptors to features
in current RGB images to estimate poses between depth updates.

\subsubsection{Pose Estimation with Reference Depth}
\label{sec:depth-assisted-pose-updates}
\label{sec:depth-reconstruction}
\label{sec:maintaining-visual-support}

On the \sysname client, we maintain a reference of 3D points
reconstructed from reference depth.
Each point $p_i$ is stored in object coordinates together
with a visual descriptor.
For each RGB image $t$ processed by the fast loop, we extract
image features and match their descriptors to those in the
reference.
Each match associates $p_i$ with an observed 2D pixel
location $u_{i,t}$ in image $t$.

We seek the rotation and translation that best align the
projected reference points with their matched image locations.
A candidate pose $\mathbf{T}\in\mathrm{SE}(3)$ maps points
from object coordinates into the current camera frame,
where $\mathrm{SE}(3)$ denotes the set of rigid transformations.
The projection function $\pi$ uses the camera intrinsics to
map camera-frame points to pixel locations, so
$\pi(\mathbf{T}p_i)$ is the predicted image location of
reference point $p_i$.
We use Perspective-n-Point (PnP) with random sample consensus
(RANSAC)~\cite{fischler1981random} to estimate the pose and
reject inconsistent matches.
For the inlier correspondence set $\mathcal{I}$ retained
by RANSAC, we seek the pose $\mathbf{T}_t$ that minimizes
the total squared reprojection error:
\begin{equation}
\mathbf{T}_t =
\underset{\mathbf{T}\in\mathrm{SE}(3)}{\arg\min}
\sum_{i\in\mathcal{I}}
\left\|\pi(\mathbf{T}p_i)-u_{i,t}\right\|^2.
\label{eq:frontend-pose}
\end{equation}
Each term measures the squared pixel distance between a
projected point and its matched image location.
The resulting $\mathbf{T}_t$ describes the object's rotation
and translation relative to the camera in image $t$.
The client provides the pose to the application only if
it passes geometric consistency checks.

To adapt to changes in appearance, we refresh the reference
points' visual descriptors using high-confidence matches
from current images.
These updates refresh the appearance information associated
with existing points while retaining their 3D coordinates.
The slow loop renews the reference geometry as described
in \S\ref{sec:tracking-state-management}.

\subsubsection{Feature Extractor Selection for Robust Tracking}
\label{sec:feature-tracking-cost}
\label{sec:visual-feature-selection}

\input{tex/tables/visual_features}

We choose the client's visual feature extractor to balance
pose accuracy, processing cost, and correspondence reliability.
\Cref{tab:visual-features} compares five extractors on our
30-sequence synthetic benchmark.
ORB (CUDA) and ALIKE-T achieve lower pose errors than the
other three extractors, with ORB achieving the lowest errors.
Although ALIKE-T has shorter matching and PnP times, its
higher feature-extraction cost increases the sum of the
reported component times, 30.84\,ms for ALIKE-T compared
with 23.26\,ms for ORB.
In our tests with the LEGO recordings (\S\ref{sec:lab-real-world}), we observed more
incorrect correspondences with ORB than with ALIKE-T.
This qualitative observation motivates our choice of ALIKE-T
as the default in \sysname, despite ORB's advantages on the benchmark.

\subsection{Proactive Tracking Updates}
\label{sec:tracking-state-management}
\label{sec:edge-reference-maintenance}
\label{sec:tracking-state-organization}

As the object or camera moves, newly visible surfaces
may not be represented by the existing 3D tracking
feature points.
We use the slow loop to reconstruct new points from
stereo observations and correct the source poses used
to place them in object coordinates.
The client continues fast-loop tracking with its
existing reference while the slow loop prepares an update.

\subsubsection{Reference Depth Updates}
\label{sec:proactive-reference-renewal}
\label{sec:depth-reference-quality}

\input{tex/figures/depth_update_study}

Estimating depth for every pose update would be too costly
for high-frame-rate tracking.
We therefore infer depth from selected stereo observations
while the fast loop estimates intermediate poses using
its existing reference.
The interval between depth updates affects how well this
reference supports tracking as the visible surfaces change.

To isolate the effect of the reference depth update
interval, we feed depth updates directly to the client
at controlled intervals, without running the slow loop.
We vary the interval between depth updates received
by the client from 0 to 2\,s in steps of 0.25\,s.
The $0$\,s setting supplies depth for every image
processed by the fast loop.
For each interval, we measure translation and rotation
RMSE across ten 600-frame moving-object sequences,
one per object at the same camera distance.

Figure~\ref{fig:depth-update-study} shows that less
frequent depth updates can substantially increase
tracking error.
At a 1\,s update interval, median errors remain much
lower than at 1.5\,s, but the spread across objects
is already large.
These results support estimating poses more frequently
than depth is refreshed, while highlighting the need
for timely reference updates as views change.
We therefore use the slow loop to supply new geometry
while the fast loop continues local pose estimation.

\subsubsection{Proactive Pose Correction}
\label{sec:pose-correction-over-time}
\label{sec:map-based-pose-estimation}
\label{sec:delayed-pose-corrections}
\label{sec:reference-correction}
\label{sec:sparse-server-observations}
\label{sec:maintaining-geometric-consistency}

Updating the client reference also requires an accurate
pose for the image from which the new points are
reconstructed.
Errors in this source pose can misplace new points
in object coordinates, even when the depth is accurate,
and affect subsequent tracking.
We therefore correct the source pose on the edge
before using it to place the new tracking feature points.

We maintain a persistent object map on the edge,
with its 3D points stored in object coordinates,
and track their pixel locations across selected
stereo observations.
When depth for a source image becomes available,
we back-project the tracked pixels into camera-frame
3D points.
We fit a rigid transformation from the corresponding
object-map points to these reconstructed points,
reject correspondences with large alignment residuals,
and refit using the remaining pairs.
The resulting transformation gives the corrected
object-to-camera pose for the source image.

The client uses this corrected pose to place the new
tracking feature points in object coordinates.
Let $s$ denote the source image, $D_s$ its depth map,
and $\mathbf{T}_s$ its corrected object-to-camera pose.
A feature at pixel $u_i$ in the source image has
object-frame coordinates
\begin{equation}
p_i =
\mathbf{T}_s^{-1}
\pi^{-1}\!\left(u_i,D_s(u_i)\right),
\label{eq:source-reference}
\end{equation}
where $\pi^{-1}$ uses the camera intrinsics and depth
to reconstruct a camera-frame 3D point.
Applying $\mathbf{T}_s^{-1}$ places that point in the
same object frame as the existing tracking feature points.

Together with their visual descriptors, the new points
form a candidate reference.
Because the object may move during edge processing,
the client validates this candidate against a current
image before adopting it.
It matches the candidate's descriptors to features
in that image and estimates the current pose using
Equation~\ref{eq:frontend-pose}.
If the estimate passes the geometric checks,
the candidate replaces the existing reference for
subsequent fast-loop updates.

%% file: tex/tables/visual_features.tex
\begin{table}[t]
\centering
\caption{Feature extractor performance comparison.
\textnormal{We measure each extractor's tracking error and
processing time on a Jetson Orin client using 30 synthetic
sequences of 600 frames each, covering ten objects at three
camera distances.}}
\label{tab:visual-features}

\begingroup
\scriptsize
\setlength{\tabcolsep}{2.5pt}

\begin{tabular*}{\columnwidth}
  {@{\extracolsep{\fill}}lrrrrrr@{}}
\toprule
& \multicolumn{3}{c}{\textbf{Tracking Error}}
& \multicolumn{3}{c}{\textbf{Processing Time (ms)}} \\
\cmidrule(lr){2-4}
\cmidrule(lr){5-7}
\textbf{Extractor}
& \textbf{T (mm)}\,$\downarrow$
& \textbf{R ($^\circ$)}\,$\downarrow$
& \textbf{Drift (mm)}\,$\downarrow$
& \textbf{Extract}\,$\downarrow$
& \textbf{Match}\,$\downarrow$
& \textbf{PnP}\,$\downarrow$ \\
\midrule

ORB (CUDA)~\cite{rublee2011orb}
& \textbf{11.16}
& \textbf{4.58}
& \textbf{7.69}
& \textbf{10.28}
& 11.36
& 1.62 \\

SIFT (CUDA)~\cite{lowe2004sift}
& 391.19
& 95.41
& 150.63
& 234.59
& 6.54
& 3.25 \\

ALIKE-T$^\dagger$~\cite{zhao2022alike}
& \underline{11.32}
& \underline{5.24}
& \underline{8.06}
& 26.71
& \textbf{2.93}
& \textbf{1.20} \\

ALIKE-N~\cite{zhao2022alike}
& 143.86
& 39.80
& 77.86
& 167.82
& \underline{3.22}
& 1.67 \\

XFeat~\cite{potje2024xfeat}
& 83.64
& 18.67
& 41.35
& \underline{19.95}
& 4.07
& \underline{1.58} \\

\bottomrule
\end{tabular*}
\endgroup

\vspace{3pt}
\begin{minipage}{\columnwidth}
\scriptsize
\raggedright
$T$ and $R$ denote query-time translation and rotation RMSE,
respectively.
Drift is the mean translation error at the end of each
sequence.
$\downarrow$ indicates that lower values are better.
Bold and underlined values mark the best and second-best
results in each column, respectively; $\dagger$ marks
the default extractor for \sysname.
\par
\end{minipage}

\end{table}

%% file: tex/figures/depth_update_study.tex
\begin{figure}[t]
\centering
\captionsetup{skip=4pt,font+={color=black}}
\includegraphics[width=\columnwidth]{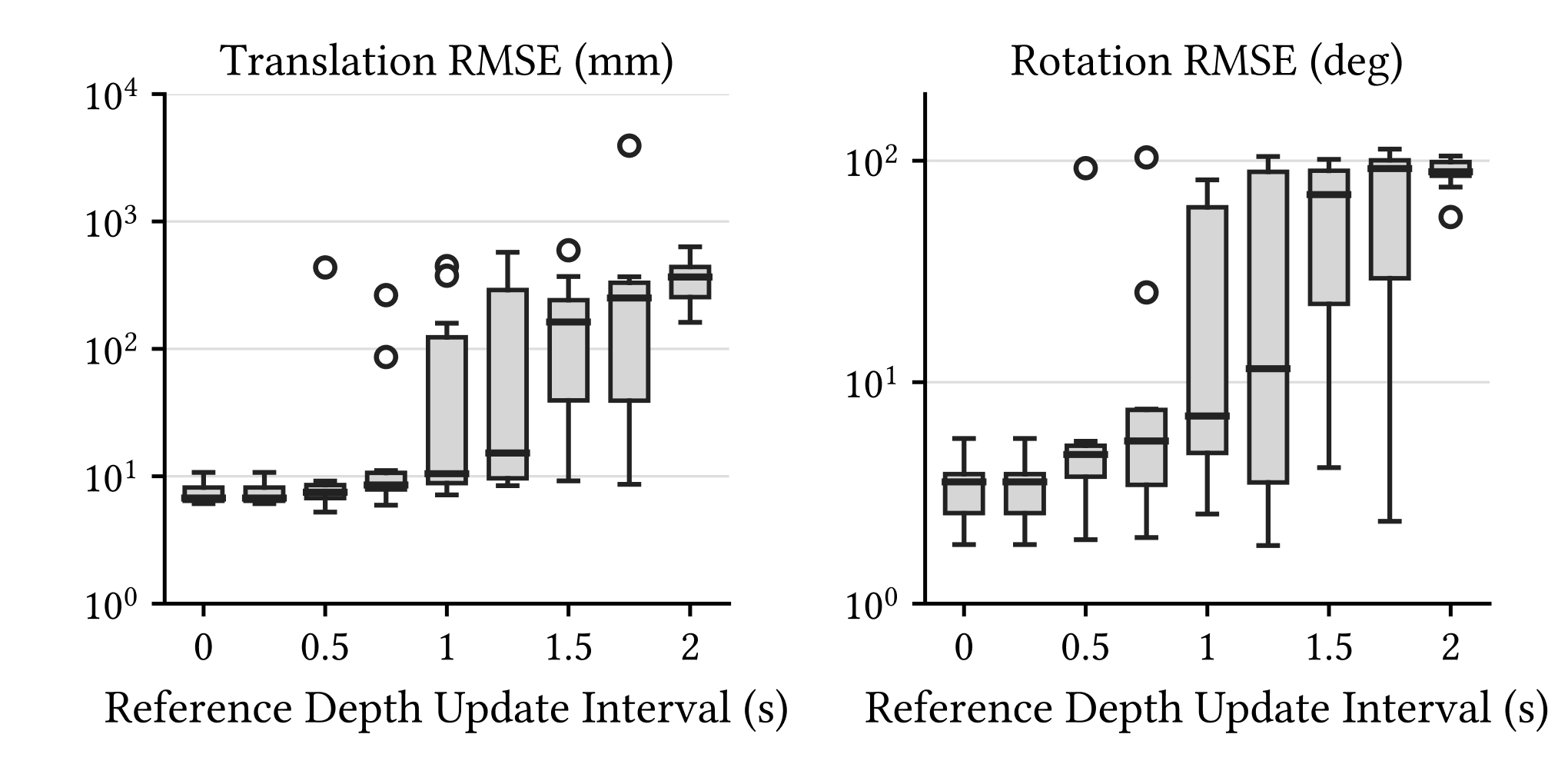}
\caption{Effect of depth-update frequency on fast-loop
tracking accuracy. \textnormal{Each box summarizes query-time RMSE across 10 synthetic video sequences.
Both error axes are logarithmic.
}}
\label{fig:depth-update-study}
\end{figure}

%% file: tex/system_design.tex
\section{Client-Edge Collaborative Tracking}
\label{sec:collaborative-tracking}
\label{sec:system-design}

\input{tex/tables/roi_traffic}

We reduce the cost and delay of reference updates
through tracking-guided cropping and task coordination.
Cropping reduces client feature-extraction work,
edge depth-inference work, and uplink traffic
(\S\ref{sec:roi}).
Task coordination keeps waiting observations recent
and overlaps client reference preparation with edge
pose correction (\S\ref{sec:async}).

\subsection{Tracking-Guided ROI Cropping}
\label{sec:roi}
\label{sec:input-reduction}
\label{sec:selective-inference}

Even on an edge GPU, stereo depth inference introduces
substantial latency.
We use matched feature locations from fast-loop tracking
to select a region of interest (ROI) around the object.
Cropping reduces the pixels processed for client feature
extraction and edge depth inference, as well as uplink
traffic.
The client selects crops for feature extraction and
stereo uploads at different stages
(\S\ref{sec:roi-prediction}).

\subsubsection{Communication Savings from ROI Cropping}
\label{sec:roi-bandwidth}
\label{sec:roi-inference}

\Cref{tab:roi-traffic} compares full-image and ROI uploads
under the same simulated link conditions
(\S\ref{sec:experimental-setup}).
Cropping reduces the mean payload per stereo observation
by 85.0\% and the mean uplink time by 82.9\%.
Across the same 30 input sequences, ROI processing
transmits 2.81 times as many stereo observations
(1,588 versus 565) while reducing total uplink payload
by 57.7\%.
Both configurations use the same reference-update policy,
but their different processing and communication costs
lead to different observation histories.
We examine the effects on processing time and depth
accuracy in \S\ref{sec:roi-depth-accuracy}.

\subsubsection{Tracking-Guided ROI Estimation}
\label{sec:roi-prediction}

\input{tex/figures/tracking_guided_roi}

\sysname uses fast-loop tracking to decide which part
of the image to crop.
Before extracting features from a new client image,
we form a bounding box around matched feature locations
from the latest completed tracking result.
We expand this box to accommodate object motion and
use it to crop the image for feature extraction
(\Cref{fig:tracking-guided-roi}).

After tracking the selected source image, we use its
matched feature locations to form the crop for stereo
uploads.
We expand the bounding box and add a leftward disparity
margin to retain corresponding pixels in the other
camera image.
We round the crop boundaries outward to the configured
grid, clip them to the image bounds, and apply the same
rectangle to both rectified stereo images.

For client feature extraction, we use the full image
when the available tracking matches are too old,
too few, or span too small a region, or when the
proposed crop covers most of the image.
The client uploads full stereo pairs when reliable
matches are unavailable for cropping or when
relocalization is active.
Section~\ref{sec:implementation} describes the crop
settings and recovery thresholds, while
Section~\ref{sec:experimental-setup} specifies the target
masks used in our experiments.

\subsection{Tracking Task Coordination}
\label{sec:async}

We coordinate client tracking and edge processing
to limit queuing delay and shorten reference updates.
We select the latest waiting inputs for tracking and
depth inference, and overlap client reference
preparation with edge pose correction.

\subsubsection{Request Admission and Queuing}
\label{sec:request-scheduling}

We process depth inference tasks sequentially.
While an inference is running, we retain only the latest
stereo observation waiting to be processed, replacing
it when a newer observation arrives.
This keeps the next depth input recent and avoids
a backlog of outdated observations.

The client also finishes processing its current image
before selecting the latest waiting image for tracking.
When capture outpaces processing, this policy skips
older waiting images to limit pose latency.
We evaluate this choice in
\S\ref{sec:collaborative-tracking-evaluation}.

A failed local pose estimate does not prevent the
client from submitting a new stereo observation.
When reliable matches are unavailable for cropping
or relocalization is active, the client uploads full
stereo pairs (\S\ref{sec:roi-prediction}).
This allows the edge to reconstruct new geometry
even when local tracking is unreliable.

\input{tex/figures/feedback_timeline}

\subsubsection{Overlapping Reference Preparation}
\label{sec:lifecycle-feedback}
\label{sec:temporal-alignment}

We overlap client reference preparation with edge
pose correction by returning reconstructed points early.
After inferring depth, the edge reconstructs 3D points
within the target mask and sends them to the client
in the source camera frame.
The client prepares these points and their visual
descriptors while the edge corrects the source pose
(\S\ref{sec:map-based-pose-estimation}).
Each returned result identifies its source image,
allowing the client to pair the points with the
corrected pose for that image.
\Cref{fig:feedback-dataflow} shows this overlap between
\emph{Prepare reference} on the client and
\emph{Track points / Register} on the edge.

After the corrected source pose arrives, the client
places the prepared 3D points in object coordinates
using Equation~\ref{eq:source-reference}.
It then uses the candidate reference to estimate
a pose in a current image with PnP and adopts the
candidate only if the estimate passes the geometric
checks (\S\ref{sec:maintaining-geometric-consistency}).
Until then, the existing reference remains in use.

%% file: tex/tables/roi_traffic.tex
\begin{table}[t]
\centering
\caption{Tracking-guided cropping reduces uplink cost.
\textnormal{We compare full-image and ROI uploads across
30 synthetic sequences of 600 frames each, covering ten
objects at three camera distances.}}
\label{tab:roi-traffic}
\label{tab:roi-communication}

\begingroup
\footnotesize
\setlength{\tabcolsep}{3pt}
\renewcommand{\arraystretch}{1.10}

\begin{tabularx}{\columnwidth}
  {@{}>{\raggedright\arraybackslash}Xrrr@{}}
\toprule
\textbf{Metric}
& \makecell[r]{\textbf{Full}\\\textbf{image}}
& \textbf{ROI}
& \makecell[r]{\textbf{Change}\\\textbf{(\%)}} \\
\midrule

\multicolumn{4}{@{}l}{\emph{Per stereo observation}} \\

Mean payload (MB) $\downarrow$
& 3.374
& \textbf{0.508}
& -85.0 \\

Mean uplink time (ms) $\downarrow$
& 404.46
& \textbf{69.24}
& -82.9 \\

\addlinespace[3pt]
\multicolumn{4}{@{}l}{\emph{Across all 30 sequences}} \\

Total uplink payload (MB) $\downarrow$
& 1906.23
& \textbf{806.07}
& -57.7 \\

Transmitted stereo observations
& 565
& 1588
& +181.1 \\

\bottomrule
\end{tabularx}
\par
\endgroup

\vspace{3pt}
\begin{minipage}{\columnwidth}
\scriptsize
\raggedright
Changes are relative to full-image uploads.
$\downarrow$ indicates lower communication cost;
bold values mark the lower costs.
Observation counts refer to transmitted stereo pairs.
Uplink times use the simulated link described in
\S\ref{sec:experimental-setup}.
\par
\end{minipage}

\end{table}

%% file: tex/figures/tracking_guided_roi.tex
\begin{figure}[t]
\centering
\captionsetup{font+={color=black}}
\includegraphics[width=\columnwidth]
  {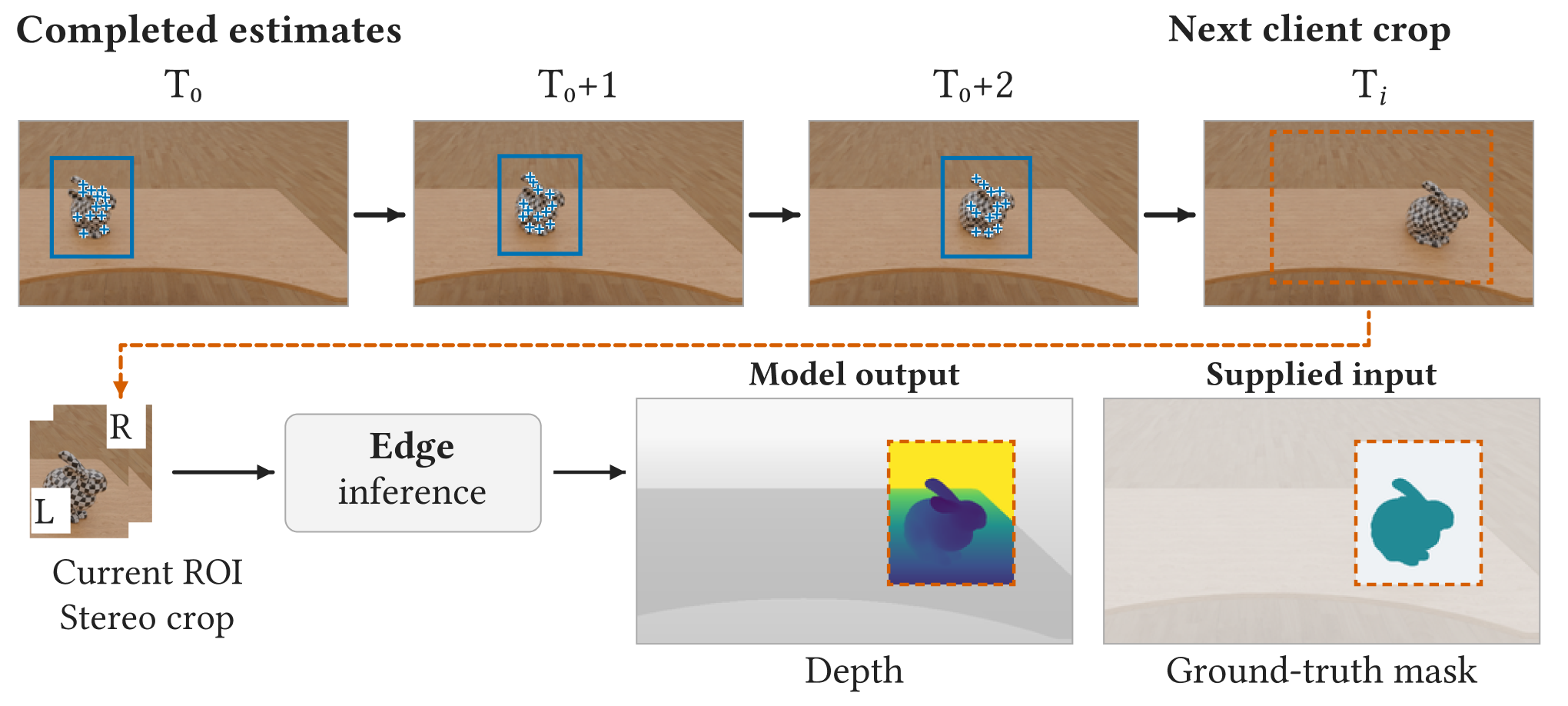}

\caption{Tracking-guided crops support client feature extraction and edge depth inference.
\textnormal{Blue boxes enclose matched image features,
and orange outlines show expanded ROIs.
The latest completed tracking result guides feature extraction in a new image, while matches from the selected source image determine its stereo upload crop.
}}
\label{fig:tracking-guided-roi}

\end{figure}

%% file: tex/figures/feedback_timeline.tex
\begin{figure}[t]
\centering
\captionsetup{font+={color=black}}
\includegraphics[width=\columnwidth]
  {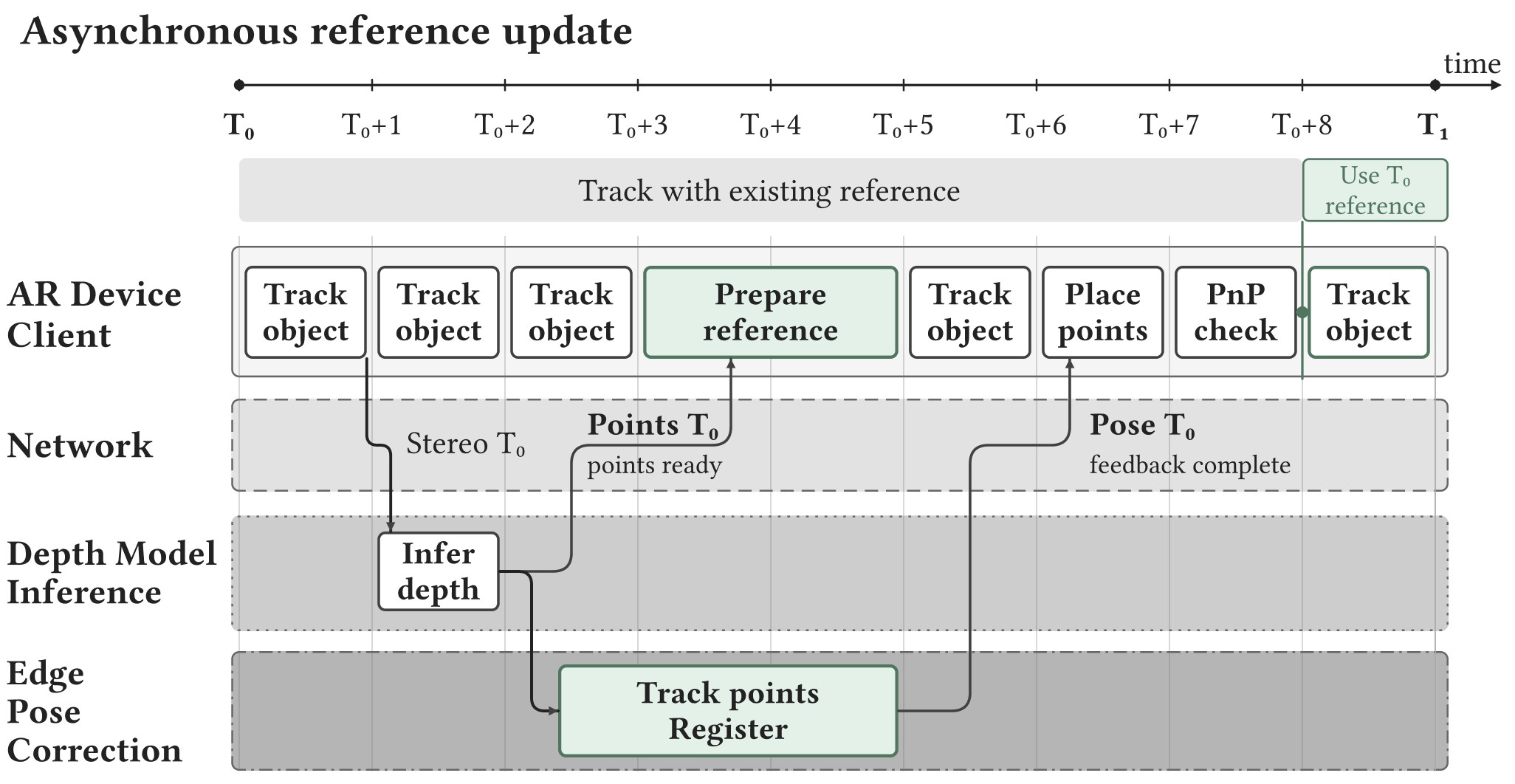}

\caption{Client reference preparation overlaps edge
pose correction.
\textnormal{
Timeline is not to scale.
The edge returns
reconstructed 3D points for observation $T_0$ before
returning the corrected source pose.
This allows \emph{prepare reference} to overlap
\emph{track points/register}.
After the pose arrives, the client places the points
in object coordinates and performs a PnP check in a
current image before adopting the new reference.}}
\label{fig:feedback-dataflow}

\end{figure}

%% file: tex/implementation.tex
\section{Implementation}
\label{sec:implementation}

\input{tex/figures/system_architecture}

\para{Software implementation.} 
We implement \sysname in Python, with GPU operators and native C++ routines for computationally intensive operations. Figure~\ref{fig:system-architecture} shows an overview of the system modules. 
The client implements feature extraction with CPU-based ALIKE-T~\cite{zhao2022alike}. For PnP calculation, it uses a C++-based native implementation for faster execution speed.
For tracking initialization, \sysname sets its metric reference using inferred depth and the initial target mask. It defines the first camera frame as the object coordinate frame.
On the edge, we use Fast FoundationStereo~\cite{wen2025fastfoundationstereo} to estimate depth from each received stereo observation. We adapt Point2Pose~\cite{lin2026point2pose} to process selected observations across successive requests, using ALIKED-N16~\cite{zhao2023aliked} for point sampling and TAPIR~\cite{doersch2023tapir} for tracking. 

\para{ROI configuration.} For client feature extraction, we double the latest supported bounding box, enforce a minimum crop size of $384\times256$ pixels, and round its dimensions up in 32-pixel increments. The client falls back to full-image processing when the support is older than four frames, contains fewer than eight inliers, or spans fewer than eight pixels along either axis. It also uses the full image when the crop covers at least 80\% of the image. For stereo uploads, we expand the source-frame bounding box by $1.5\times$, enforce a minimum extent of 64 pixels, and add 416 pixels of leftward disparity context. We round the crop boundaries outward to a 32-pixel grid and clip them to the image. Two consecutive client tracking failures trigger a relocalization request when the reference depth is more than 30 frames old.

%% file: tex/figures/system_architecture.tex
\begin{figure}[t]
\centering
\captionsetup{font+={color=black}}
\includegraphics[width=\columnwidth]{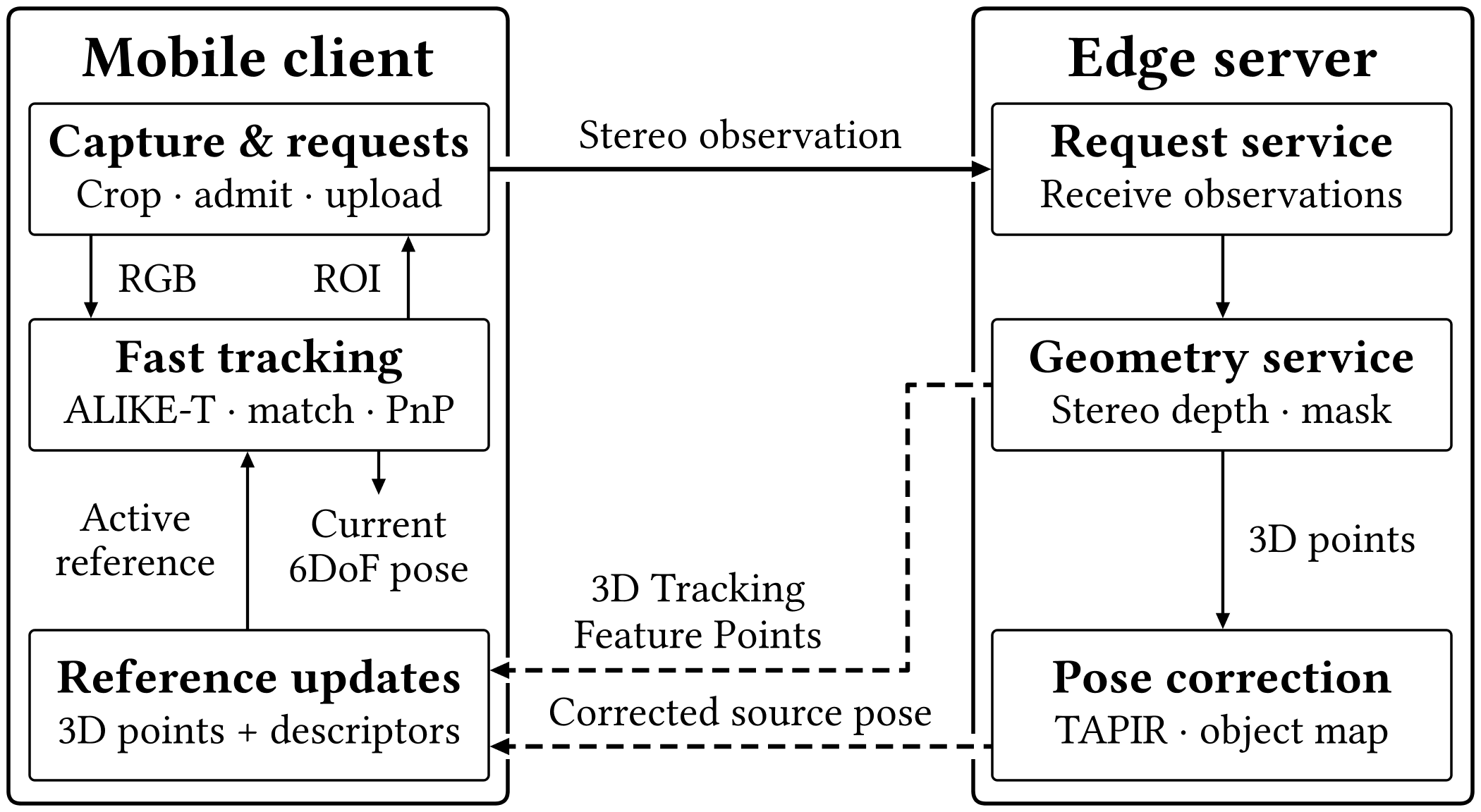}
\caption{\sysname architecture. \textnormal{
The client maintains an adopted 3D reference for pose estimation. The edge preserves its object map and video-tracking state across stereo requests. Separate returns of camera-frame 3D points and the corrected source pose allow the client to prepare a replacement reference while edge pose correction continues.
}}
\label{fig:system-architecture}
\end{figure}

%% file: tex/evaluation.tex
\section{Evaluation}
\label{sec:evaluation}

\input{tex/figures/real_world_capture}

We evaluate \sysname on both real-world and synthetic datasets.
Synthetic stereo sequences support independent scoring and controlled comparisons under the same motion. Real stereo recordings show how the projected model follows physical object motion.

\para{Experimental Setup.}\label{sec:experimental-setup} To capture real-world object stereo images, we use an XREAL Beam Pro~\cite{xrealbeampro} device, which has a hardware-synchronized stereo camera, and a LEGO Wheel Loader.
Figure~\ref{fig:real-world-capture} shows the stereo capture setup for the real-world demonstration.
We use an NVIDIA Jetson Orin Nano Super as an emulated computing platform for AR headsets.  For the edge server, our default configuration is a compute node with one NVIDIA L40S GPU. Section~\ref{subsec:edge-gpu-performance} compares four edge GPU configurations. For the component study, we also measure client CPU operations on the edge server. These include cropping, stereo encoding, matching, reference preparation, and pose estimation.

For controlled system comparisons, we use device-calibrated replay with Python event scheduling, ns-3~\cite{riley2010ns3} TCP simulation, and measured component service times. Two nodes represent the client and edge server, connected by a full-duplex point-to-point link. The link provides 100\,Mbps in each direction with an 8\,ms one-way propagation delay. We configure a 100-packet drop-tail queue at each sender and inject no random packet loss. This fixed link models transport between the two endpoints; it does not model cellular or Wi-Fi radio access.

\para{Baselines.}
We compare \sysname with FoundationPose~\cite{wen2024foundationpose}, Point2Pose~\cite{lin2026point2pose}, and BundleSDF~\cite{wen2023bundlesdf}.
FoundationPose receives a metric CAD model and an initial mask; the other methods build object representations from observations.
All methods use Fast FoundationStereo predictions.
Point2Pose uses SuperPoint sampling~\cite{detone2018superpoint}, TAPIR tracking~\cite{doersch2023tapir} at 256x256 resolution, and residual-based SVD registration.
BundleSDF retains its native registration and map optimization.

In the synthetic experiments, we use Blender~\cite{blender_software} to generate ground-truth target masks.
We provide these masks to \sysname, Point2Pose, and BundleSDF to control segmentation quality.
Real recordings use masks prepared offline with SAM~2~\cite{ravi2024sam2} (Section~\ref{sec:real-data}).
The replay loads these masks without running a segmentation model, so reported tracking times exclude mask generation.
We reserve ground-truth depth and poses for independent scoring.
A fixed first-frame alignment maps runtime poses into dataset coordinates during evaluation.

\para{Metrics.}
We measure \emph{query-time RMSE} at the latest available pose at every camera timestamp, including timestamps without a new publication.
Additionally, we measure \emph{source-frame RMSE} to score poses at their capture times.
We score initialization separately and pool subsequent errors across the stated sequences.
\emph{Pose latency} measures the latency time between stereo capture and pose estimation completion.

We use \emph{output coverage} to measure the percentage of noninitial input frames with a newly published pose.
We count each frame once and retain skipped and failed inputs in the denominator.
An older pose reused at a later query does not count as a new output.
Each method keeps only the latest waiting image.
Longer processing times therefore leave more inputs without a new pose.
Note that tracking failures also reduce coverage.
Coverage measures pose delivery, and RMSE measures pose accuracy.
We count depth returns, accepted source poses, and adopted client references separately.

\input{tex/figures/scene_outputs}

\subsection{Dataset Generation}
\label{sec:dataset}

\subsubsection{Real-World Data Collection}
\label{sec:real-data}

We recorded a LEGO Technic Volvo L120 Electric Wheel Loader (set 42209)~\cite{lego2025volvol120} rotating and translating across a laboratory tabletop. An XREAL Beam Pro mounted on a tripod captured $1280\times720$ stereo images at 30~Hz with its rear cameras. Figure~\ref{fig:real-world-capture} shows the capture arrangement and the stereo-camera coordinate axes. We rectified the stereo views using a calibration estimated from the printed board. We prepared the target masks offline. A first-image prompt identified the cab and chassis, and SAM~2~\cite{ravi2024sam2} propagated the target mask forward.

\subsubsection{Synthetic Data Generation}
\label{sec:synthetic-data}

We use Blender to generate synthetic data for accurate quantitative evaluation.
Our Blender data generation uses a HoloLens-inspired stereo arrangement~\cite{ungureanu2020hololens}. We set the synthetic RGB resolution to $1280\times720$, the capture rate to 30~FPS, and the baseline to 98.6\,mm. Each frame contains synchronized left and right images from the calibrated virtual rig.

\begin{table}[t]
\centering
\Small
\captionsetup{font+={color=black}}
\caption{Composition of the synthetic dataset. \textnormal{Thirty 600-frame sequences cover ten objects at three camera distances. Stanford Bunny~\cite{turk1994zippered} and Blender Suzanne~\cite{blender_suzanne} each contribute an additional 5,400-frame sequence at the nearest distance. All sequences run at 30~FPS.}}
\label{tab:synthetic-dataset}
\begin{tabular*}{\columnwidth}{@{\extracolsep{\fill}}lrr@{}}
\toprule
Group & Sequences & Frames/seq. \\
\midrule
Bunny and Suzanne & 6 & 600 \\
Eight LM-O objects~\cite{brachmann2014objectcoordinates} & 24 & 600 \\
Bunny and Suzanne long & 2 & 5,400 \\
\bottomrule
\end{tabular*}
\end{table}

Figure~\ref{fig:scene-outputs} shows how one scene produces the inputs and references needed for controlled comparisons. Stereo RGB images provide inference input. Rendered depth supplies a reference for scoring predicted depth, and target masks provide the segmentation control. Object poses supply an independent motion reference. These synchronized outputs let each tracking method use the same motion and image sequence, with separate references for scoring.

The dataset contains Stanford Bunny~\cite{turk1994zippered} and Blender Suzanne~\cite{blender_suzanne}.
It also includes eight meshes from LINEMOD-Occlusion (\mbox{LM-O})~\cite{brachmann2014objectcoordinates}: ape, can, cat, driller, duck, eggbox, glue, and holepuncher.
We obtain the LM-O meshes from the BOP benchmark~\cite{bopdatasets}. The objects use checkerboard textures under fixed lighting, providing controlled appearance across the shape and viewing-distance comparisons. The short sequences place each object at nominal camera-axis distances of approximately 1.16, 1.55, and 1.95\,m. Longer range reduces apparent target size and stereo disparity, testing both feature support and depth sensitivity. Object scale is fixed across its distance variants, while arc radius follows the corresponding camera setup.

Short and long sequences test different aspects of sustained tracking. The 30 short sequences combine arc translation with a complete $360^\circ$ rotation about the vertical axis over 600 frames (20\,s). The object moves along the arc at approximately 6.2--6.4\,cm/s across the three camera distances. Its angular speed is approximately $18^\circ$/s.

The two 5,400-frame sequences test drift and reference renewal over 180\,s. Bunny and Suzanne each follow the same arc in short sequence and move back and forth, taking 20\,s per traversal. Translation and rotation slow smoothly to zero at each endpoint before reversing. Translation speed averages about 6.4\,cm/s and peaks at 10.1\,cm/s. Angular speed averages $18^\circ$/s and peaks at $28.3^\circ$/s. Table~\ref{tab:synthetic-dataset} summarizes the 32 sequences, comprising 28,800 frames.

Blender exports synchronized camera calibration, depth maps, target masks, and object poses for every frame. The pose labels describe the object's position and orientation relative to the camera. They use the same object origin throughout a sequence, with the fixed model scale stored separately. We render RGB images and annotations in separate passes and check their frame correspondence. \sysname builds its tracking reference from image features and predicted depth. Ground-truth depth and poses support independent scoring. The exported object models provide the CAD input for FoundationPose.

\input{tex/figures/real_world}

\input{tex/figures/qualitative_suzanne}

\input{tex/tables/benchmark}

\subsection{Lab-based Real-world Evaluation}
\label{sec:lab-real-world}

In stereo recordings of a LEGO Wheel Loader, the projected model follows the object's rotation and translation (Figure~\ref{fig:real-world-anchoring}). The full views show its motion across the tabletop, and the enlargements show the model's alignment with the loader. We replay rectified stereo images through \sysname. Section~\ref{sec:real-data} describes the capture setup. At each exposure, we project the model using the latest published pose available at that time. We align the model once to the first stereo pair of each recording and keep its articulation fixed thereafter.

\input{tex/figures/pose_accuracy}

\subsection{End-to-End Anchoring Performance}
\label{sec:benchmark}

We evaluate how depth availability affects end-to-end anchoring and whether \sysname sustains tracking over longer sequences.
We first compare the four systems with online depth generation over the 30 synthetic sequences (Table~\ref{tab:anchoring-benchmark}(a)).
\sysname achieves the lowest mean pose latency and highest output coverage among the four systems.
It reduces mean pose latency by 85.4\% relative to FoundationPose and improves query-time pose accuracy.
It publishes new poses for 88.7\% of noninitial input frames, compared with 1.1--11.8\% for the baselines.
The client continues estimating poses from existing reference depth while the edge computes new depth.

We next supply the same predicted depth directly and exclude its generation time (Table~\ref{tab:anchoring-benchmark}(b)).
\sysname maintains similar translation and rotation RMSEs across the two depth conditions.
Its mean pose latency remains below 50\,ms, with 87.1\% output coverage.
\sysname has lower query-time pose errors than Point2Pose and BundleSDF.
FoundationPose achieves lower error and latency in this setting, and both FoundationPose and Point2Pose have higher output coverage.
These results suggest that our tracking design can also serve devices that obtain depth directly from sensors.

With online depth generation, \sysname's projected box and axes stay closer to ground truth as Suzanne turns (Figure~\ref{fig:qualitative-suzanne}).
The lower pose latency in Table~\ref{tab:anchoring-benchmark}(a) helps explain this alignment.
\sysname publishes poses sooner, so the projection uses an estimate from a more recent image.
The baselines take longer to publish poses, so their overlays lag behind the object's changing position and orientation.

To evaluate sustained tracking, we compare 180\,s runs with 20\,s runs of the same objects at the same camera distance.
Query-time translation and rotation RMSEs remain comparable to those in the short runs (Figure~\ref{fig:evaluation-pose-accuracy}\subref{fig:accuracy-long-sequences}).
Mean pose latency increases by less than 4\,ms relative to the corresponding short runs, while tail latency is lower (Figure~\ref{fig:evaluation-timing}\subref{fig:timing-long-sequences}).

\subsection{Effectiveness of Client-Edge Collaborative Tracking}
\label{sec:collaborative-tracking-evaluation}
\label{sec:geometric-feedback-evaluation}
\label{sec:ablation}

We examine client-edge collaborative tracking accuracy and latency. We compare the full setup with four variants across the 30 synthetic sequences, including depth-generation time. Figures~\ref{fig:evaluation-pose-accuracy}\subref{fig:accuracy-coordination} and~\ref{fig:evaluation-timing}\subref{fig:timing-coordination} report query-time pose error and pose latency for each configuration.

We first examine whether the initial reference can support tracking throughout a sequence (\emph{No depth update}). This variant keeps the initial 3D reference and makes no further depth requests. The full setup renews the reference with points from newly visible surfaces as the object moves. Without renewal, query-time translation RMSE reaches $36.7\times$ the full setup's value. Mean pose latency remains similar.

To measure the value of pose updates between edge results, we let the application receive only accepted edge poses (\emph{No client pose}). This comparison preserves the full setup's request history and client processing costs. Removing the client's intermediate outputs raises mean pose latency to 494.19\,ms. Query-time translation and rotation errors also increase. The client outputs help the application follow object motion while the edge processes new observations.

For reference placement, we evaluate the benefit of edge pose correction. In this variant, the client places returned 3D points using its own pose estimate for its input image. The full setup uses the edge-corrected pose for that image. Edge correction reduces query-time translation RMSE by 81.4\% and also improves rotation accuracy.

The final comparison examines whether processing every captured image improves tracking (\emph{All frames}). The client processes waiting images in capture order. In the full setup, it finishes its current image and then selects the latest waiting one. Selecting the latest image reduces mean pose latency from 1.65\,s to 44.92\,ms. Query-time translation and rotation errors also decrease.

\input{tex/figures/evaluation_timing}

\subsection{Impact of ROI Cropping}
\label{sec:system-performance}
\label{sec:roi-depth-accuracy}

To study how ROI cropping affects depth accuracy and system performance, we compare the system accuracy under tracking-guided ROI image cropping with full-image tracking. Both configurations use the same depth model and reference-update policy across the 30 synthetic sequences.

We first examine how the reduced image context affects depth accuracy (Table~\ref{tab:roi-depth-accuracy}). For each condition, we compute mean absolute error (MAE) and root mean square error (RMSE) against ground-truth camera-Z depth. We score both predictions on the same target pixels in frames processed by both runs. ROI slightly increases pooled depth error on these matched frames: MAE rises by 0.33\,mm and RMSE by 0.82\,mm. Both conditions retain all target-mask pixels. Overall, we observe no significant differences in depth estimation errors given full image v.s. ROI-cropped image.

We next examine the stereo depth inference latency. In Figure~\ref{fig:roi-component-time}, we observe that ROI cropping cuts mean depth-inference time by 74.9\% and feature-extraction time by 76.7\%. With ROI cropping, the edge spends slightly more time per request on video tracking and registration. The video tracker uses the same input resolution in both configurations, so cropping does not reduce its input size. Faster depth inference and transmission also change which frames the edge processes. These differences in the processed frame sequence may contribute to the higher average tracking cost.

\input{tex/tables/roi_depth_accuracy}

Additionally, we observe that ROI cropping latency reduction also improves tracking accuracy over time. Specifically, ROI cropping reduces mean pose estimation latency by 67.5\% (Figure~\ref{fig:evaluation-timing}\subref{fig:timing-roi}). It also improves query-time translation and rotation accuracies (Figure~\ref{fig:evaluation-pose-accuracy}\subref{fig:accuracy-roi}).
Finally, our measurement also reveals that ROI processing sends more observations with less total uplink traffic. It reduces the total payload by 57.7\% relative to full images (Table~\ref{tab:roi-traffic}). 

\input{tex/figures/roi_component_costs}

\subsection{Pose Estimator Performance Analysis}
\label{sec:edge-estimator-comparison}

We evaluate the edge pose correction performance on different feature estimators
We compare our Point2Pose-based estimator~\cite{lin2026point2pose} with Pointcloud Mapping~\cite{segal2009gicp}, another commonly-used pose estimator. Because the corrected pose is used to place new reference points in the object's coordinate frame, pose errors can shift or rotate these points and affect subsequent tracking. Faster correction makes the pose available sooner for reference updates.

Both estimators process the same RGB-D observations from the 30 synthetic sequences, in the same order on the L40S server. Both use predicted depth and supplied ground-truth masks. In Figure~\ref{fig:evaluation-pose-accuracy}\subref{fig:accuracy-edge-estimator}, we compare input-frame poses against ground truth on shared successful outputs. Figure~\ref{fig:evaluation-timing}\subref{fig:timing-edge-estimator} compares the processing latency for edge pose correction. The measurement includes all processing attempts, including those that return no pose. 
We start timing when the RGB-D input is ready and stop when the estimator finishes pose correction and object-map update.

Overall, we observe that our Point2Pose-based estimator achieves lower rotation error with similar translation error. It reduces rotation RMSE by 62.7\%. Our estimator reduces the mean processing time for edge pose correction by 48.9\% compared with Pointcloud Mapping. It also achieves a shorter mean processing time for the slowest 1\% of attempts.

\subsection{Impacts of Edge Processing Latency}
\label{subsec:edge-gpu-performance}

We compare four edge hardware configurations using the same stereo input sequences, model weights, and networking across the 30 synthetic sequences. Figure~\ref{fig:appendix-edge-gpu} shows query-time pose error and timing results. The timing panels compare the overall mean with the mean of the slowest 1\% of samples. 
We observe that the L40S edge achieves the best query-time accuracy even though the A100 edge completes edge requests sooner. Mean client pose latency differs by at most 1.2\,ms across the four configurations. Tail latency reveals larger differences: the slowest 1\% of pose publications average 99.49\,ms on the L40S and 117.68\,ms on the H100 edge. The H100 edge also has the largest query-time errors. This pattern suggests that occasional delays in pose delivery contribute to the accuracy loss.

\input{tex/figures/appendix_edge_gpu}

%% file: tex/figures/real_world_capture.tex
\begin{figure}[t]
  \centering
  \captionsetup{skip=4pt,font+={color=black}}
  \captionsetup[subfigure]{position=top,skip=3pt,font+={color=black}}
  \begin{subfigure}[t]{.49\linewidth}
    \includegraphics[width=\linewidth]{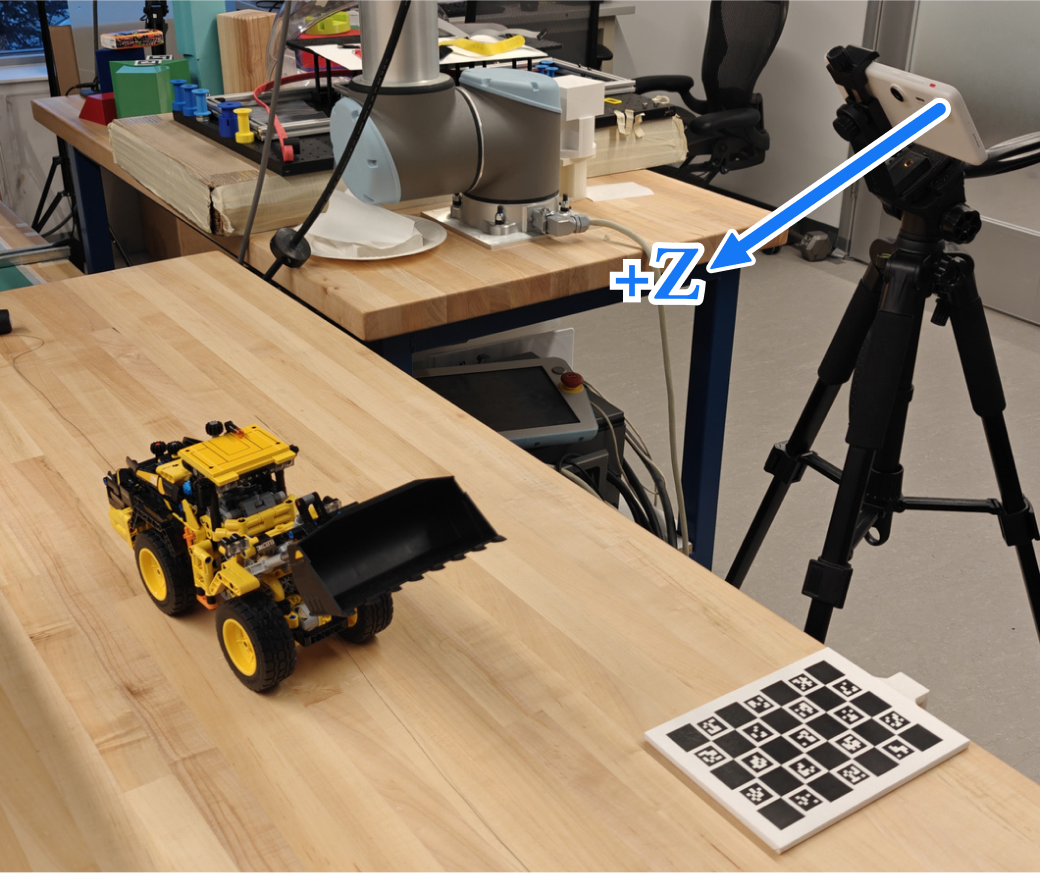}
    \caption{Capture setup}\label{fig:real-world-capture-context}
  \end{subfigure}\hfill
  \begin{subfigure}[t]{.49\linewidth}
    \includegraphics[width=\linewidth]{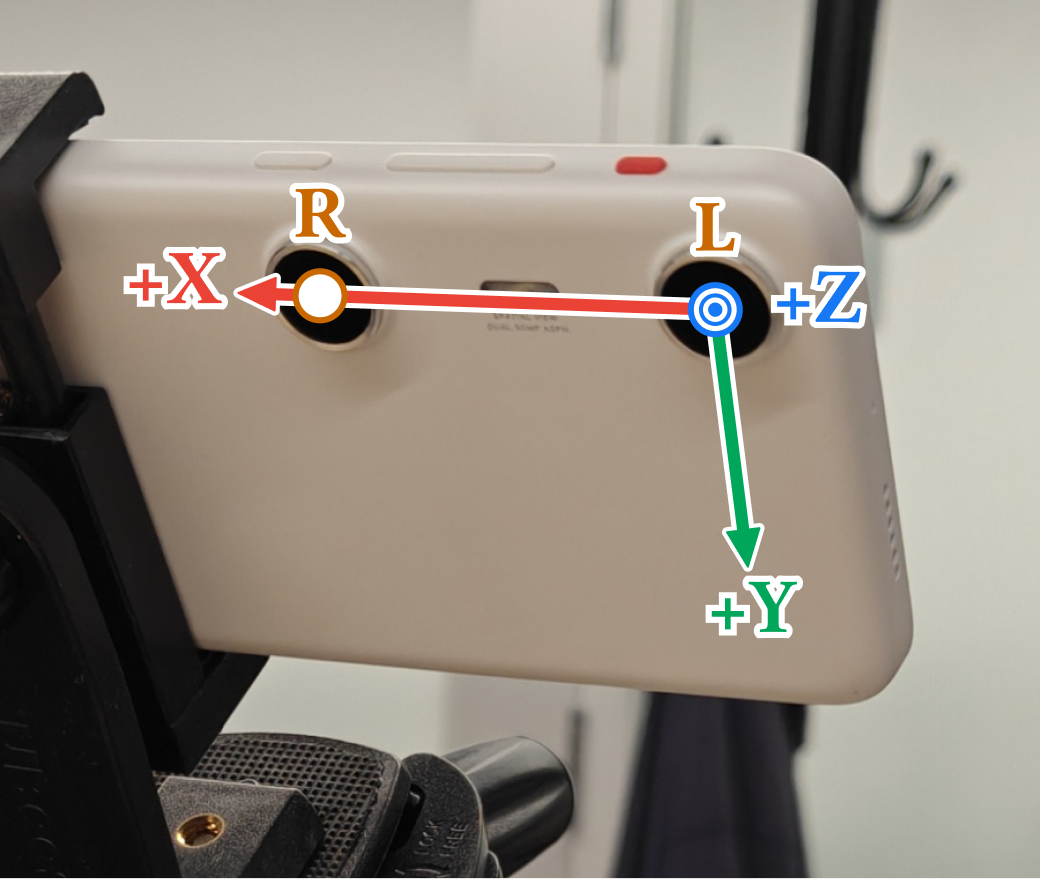}
    \caption{Camera axes}\label{fig:real-world-camera-axes}
  \end{subfigure}
  \caption{Stereo capture setup for the real-world recordings. \textnormal{(a) An XREAL Beam Pro~\cite{xrealbeampro} records a LEGO Wheel Loader~\cite{lego2025volvol120} on the tabletop. (b) The camera-axis diagram shows the coordinate directions of the stereo cameras.}}
  \label{fig:real-world-capture}
\end{figure}

%% file: tex/figures/scene_outputs.tex
\begin{figure*}[t]
\centering
\captionsetup{font+={color=black}}
\includegraphics[width=\textwidth]{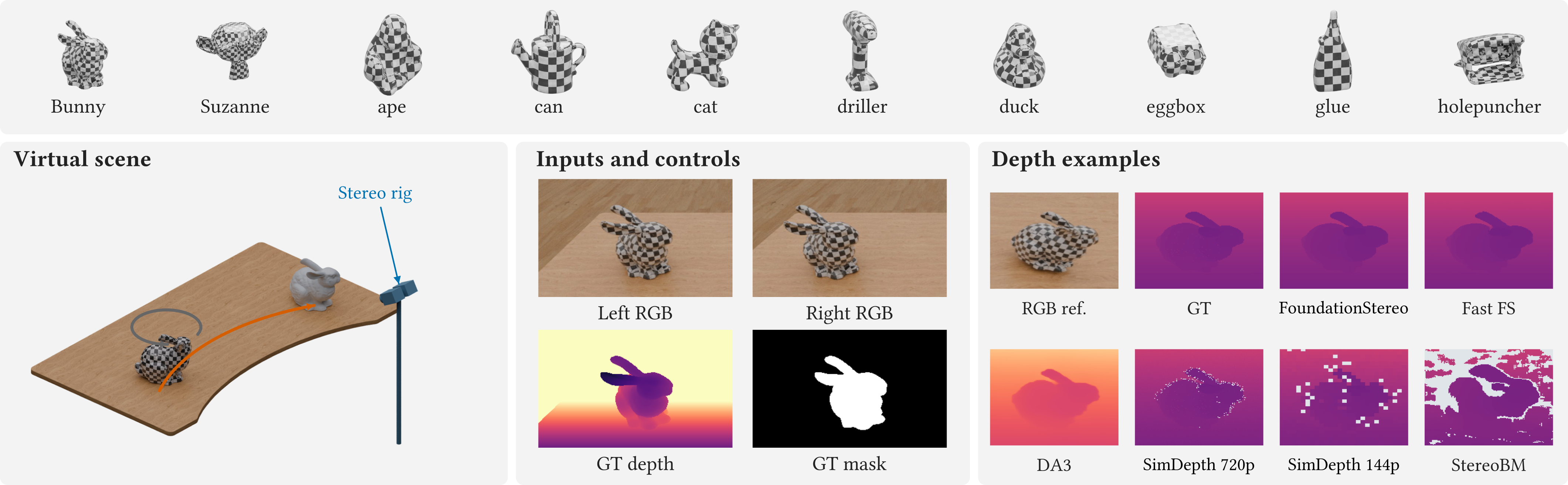}
\caption{Synthetic scenes provide synchronized tracking inputs
and ground-truth references.
\textnormal{The top row shows the ten target objects:
Stanford Bunny, Blender Suzanne, and eight LM-O objects.
The scene view illustrates the object trajectory, while
the remaining panels show synchronized stereo RGB images,
ground-truth depth, and the supplied target mask.
We use ground-truth depth to evaluate the accuracy
of predicted depth.}}
\label{fig:scene-outputs}
\end{figure*}

%% file: tex/figures/real_world.tex
\begin{figure}[t]
  \centering
  \captionsetup{skip=4pt,font+={color=black}}
  \captionsetup[subfigure]{position=bottom,font={small,color=black},labelfont=normalfont,justification=centering,skip=2pt}
  \begin{subfigure}[t]{\linewidth}
    \centering
    \includegraphics[width=\linewidth]{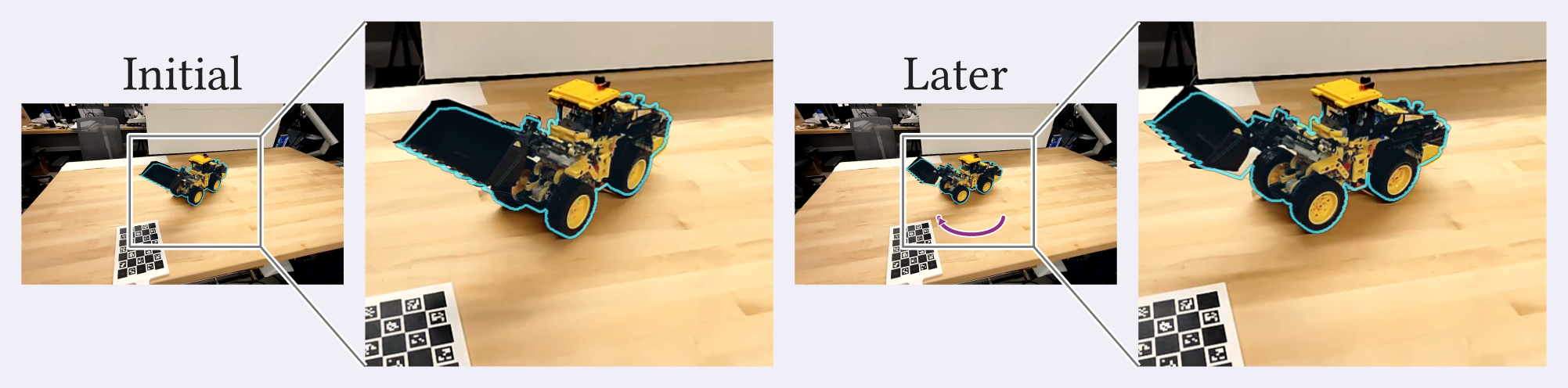}
    \caption{Rotation sequence}\label{fig:real-world-rotation}
  \end{subfigure}
  \par\vspace{3pt}
  \begin{subfigure}[t]{\linewidth}
    \centering
    \includegraphics[width=\linewidth]{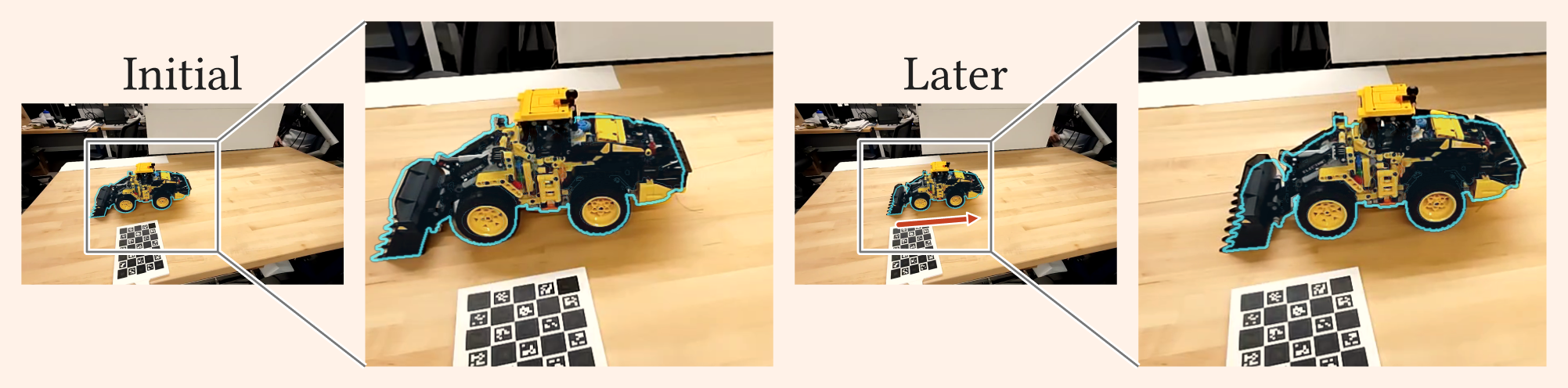}
    \caption{Translation sequence}\label{fig:real-world-translation}
  \end{subfigure}
  \caption{\sysname follows the loader's rotation and translation in two recorded sequences. \textnormal{Each row pairs full views with enlargements at an initial and a later moment. Cyan contours show the model projected with the latest available pose. The curved and straight arrows indicate rotation and translation directions, respectively.}}
  \label{fig:real-world-anchoring}
\end{figure}

%% file: tex/figures/qualitative_suzanne.tex
\begin{figure}[t]
    \centering
    \captionsetup{font+={color=black}}
    \includegraphics[width=\columnwidth]{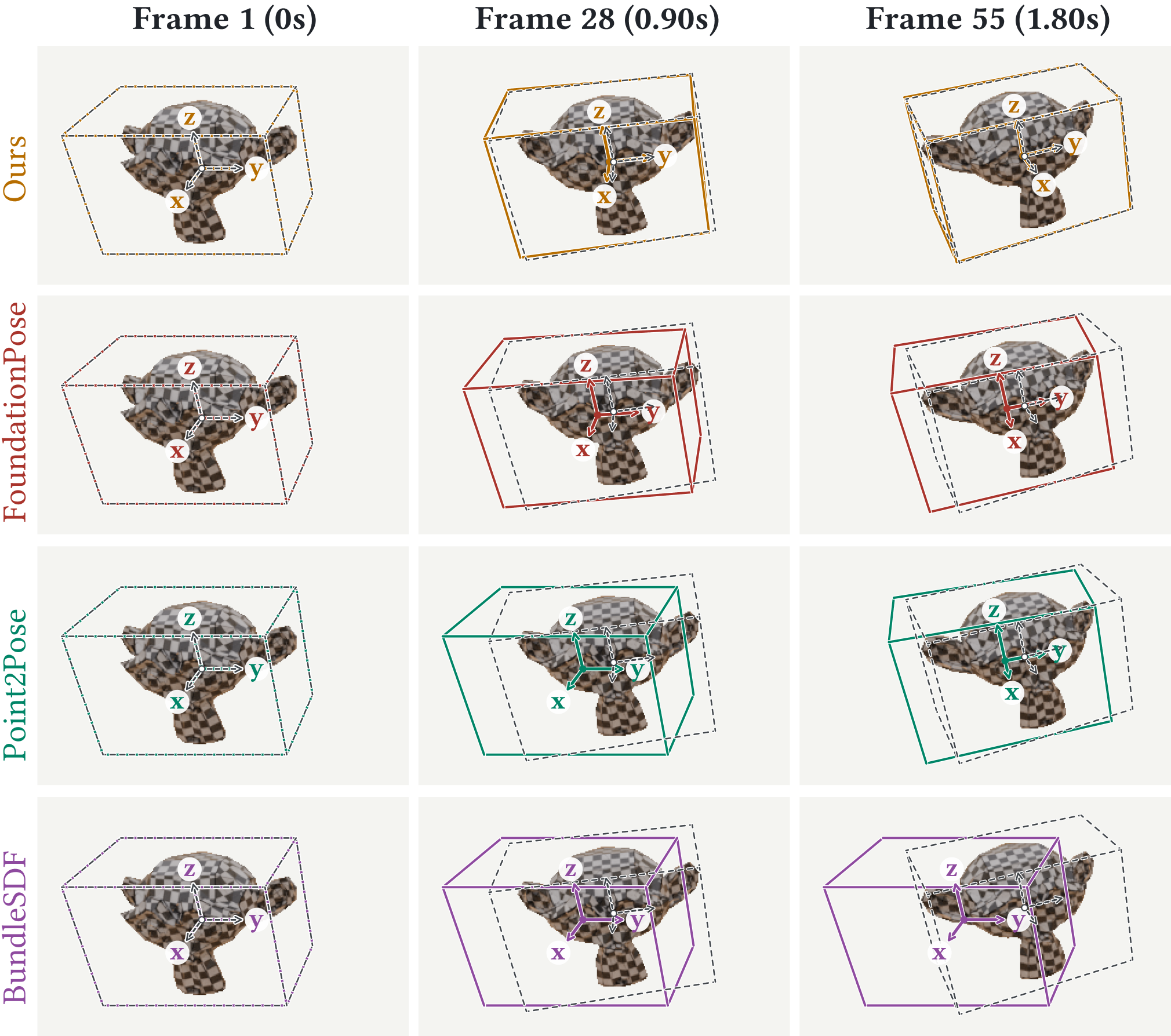}
    \caption{Qualitative comparison of pose tracking on Suzanne~\cite{blender_suzanne}. \textnormal{As Suzanne turns, \sysname{}'s projected box and axes remain closer to ground truth than the baseline projections. Colored boxes and coordinate axes show each method's latest available pose versus the ground-truth pose shown by dark dashed lines.}}
    \label{fig:qualitative-suzanne}
\end{figure}

%% file: tex/tables/benchmark.tex
\begin{table}[t]
\centering
\captionsetup{font+={color=black}}
\caption{Pose accuracy and delivery of \sysname versus three object trackers. \textnormal{Results use device-calibrated replay over 30 synthetic sequences of 600 frames each. Both panels use predicted Fast FoundationStereo depth. }}
\vspace{-1em}
\label{tab:anchoring-benchmark}
\begingroup\scriptsize
\setlength{\tabcolsep}{3pt}
\begin{tabular*}{\columnwidth}{@{\extracolsep{\fill}}lrrrr@{}}
\toprule
 & \multicolumn{2}{c}{Query-time RMSE} & \multicolumn{2}{c}{Pose Delivery} \\
\cmidrule(lr){2-3}\cmidrule(l){4-5}
Method & T (mm) & R ($^\circ$) & \makecell{Mean latency\\(ms)} & \makecell{Coverage\\(\%)} \\
\midrule
\multicolumn{5}{l}{\textit{(a) Depth generation included}} \\
FoundationPose~\cite{wen2024foundationpose} & \underline{29.05} & \underline{9.37} & \underline{307.52} & \underline{11.76} \\
Point2Pose~\cite{lin2026point2pose} & 87.83 & 23.33 & 325.75 & 10.83 \\
BundleSDF~\cite{wen2023bundlesdf} & 500.80 & 105.22 & 5109.19 & 1.07 \\
Ours & \textbf{11.32} & \textbf{5.24} & \textbf{44.92} & \textbf{88.69} \\
\midrule
\multicolumn{5}{l}{\textit{(b) Predicted depth supplied as input}} \\
FoundationPose~\cite{wen2024foundationpose} & \textbf{4.81} & \textbf{2.69} & \underline{23.13} & \textbf{99.72} \\
Point2Pose~\cite{lin2026point2pose} & 37.23 & 72.20 & \textbf{18.70} & \underline{96.80} \\
BundleSDF~\cite{wen2023bundlesdf} & 568.15 & 104.51 & 2507.39 & 1.95 \\
Ours & \underline{10.98} & \underline{5.04} & 46.74 & 87.07 \\
\bottomrule
\end{tabular*}
\endgroup
\end{table}

%% file: tex/figures/pose_accuracy.tex
\begin{figure*}[t]
\centering
\captionsetup{skip=4pt,font+={color=black}}
\captionsetup[subfigure]{font={small,color=black},labelfont=normalfont,justification=centering,skip=2pt}
\begin{subfigure}[t]{0.20\textwidth}
  \centering
  \includegraphics[width=\linewidth]{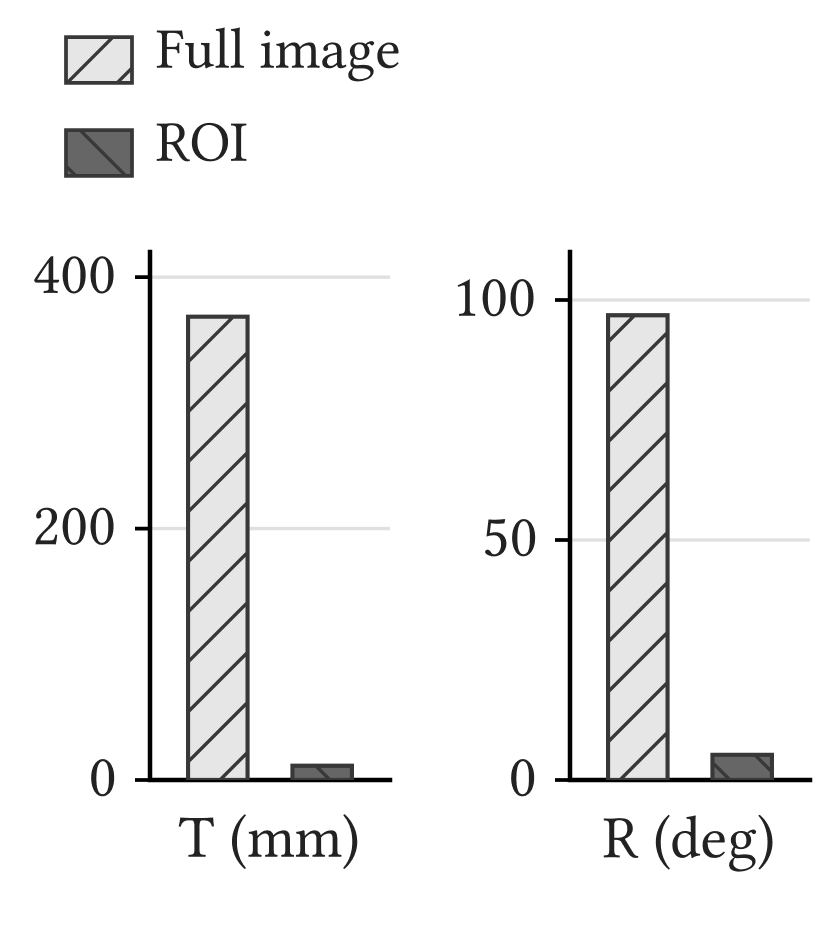}
  \caption{ROI processing}
  \label{fig:accuracy-roi}
\end{subfigure}\hfill
\begin{subfigure}[t]{0.36\textwidth}
  \centering
  \includegraphics[width=\linewidth]{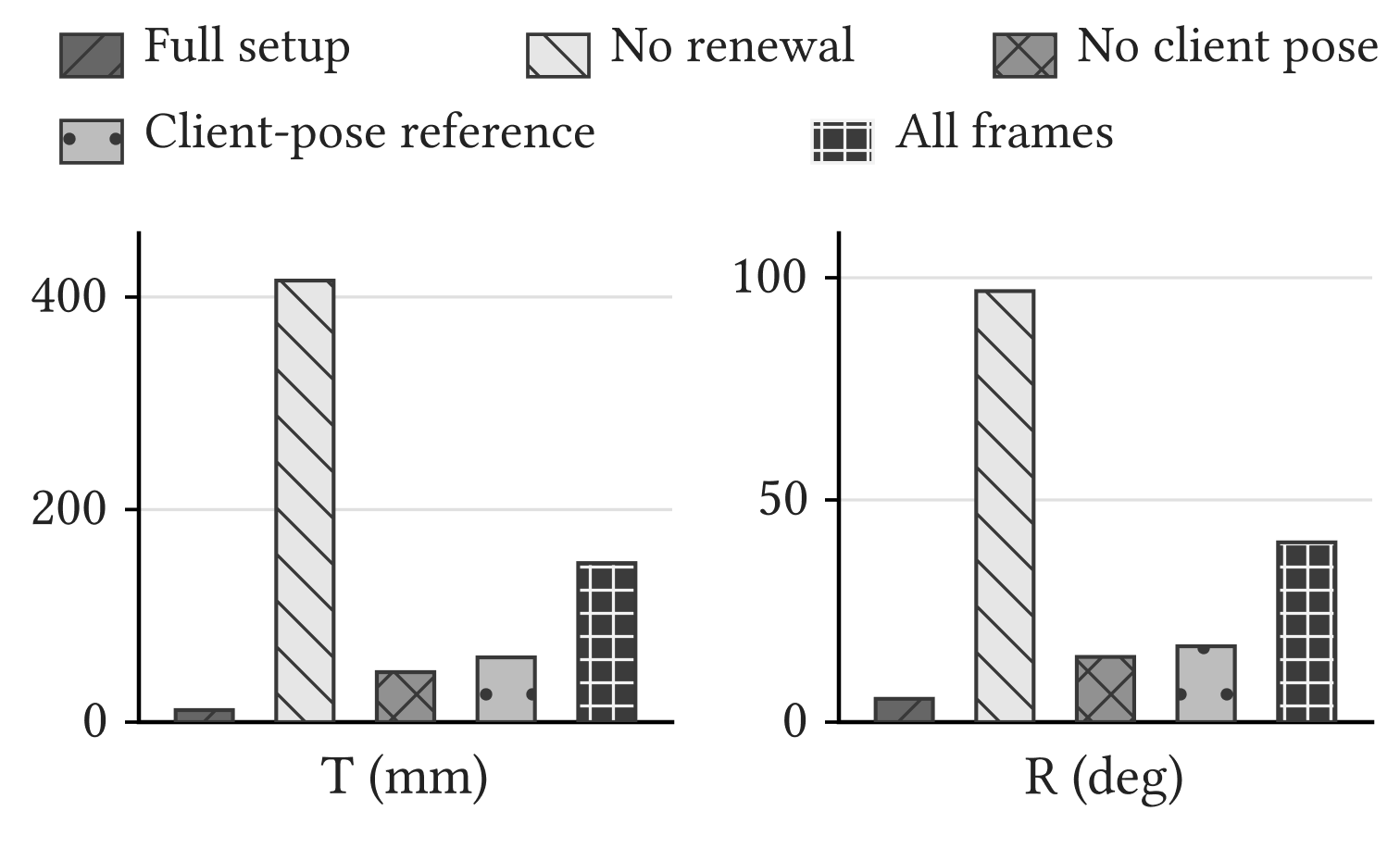}
  \caption{Client--edge coordination}
  \label{fig:accuracy-coordination}
\end{subfigure}\hfill
\begin{subfigure}[t]{0.20\textwidth}
  \centering
  \includegraphics[width=\linewidth]{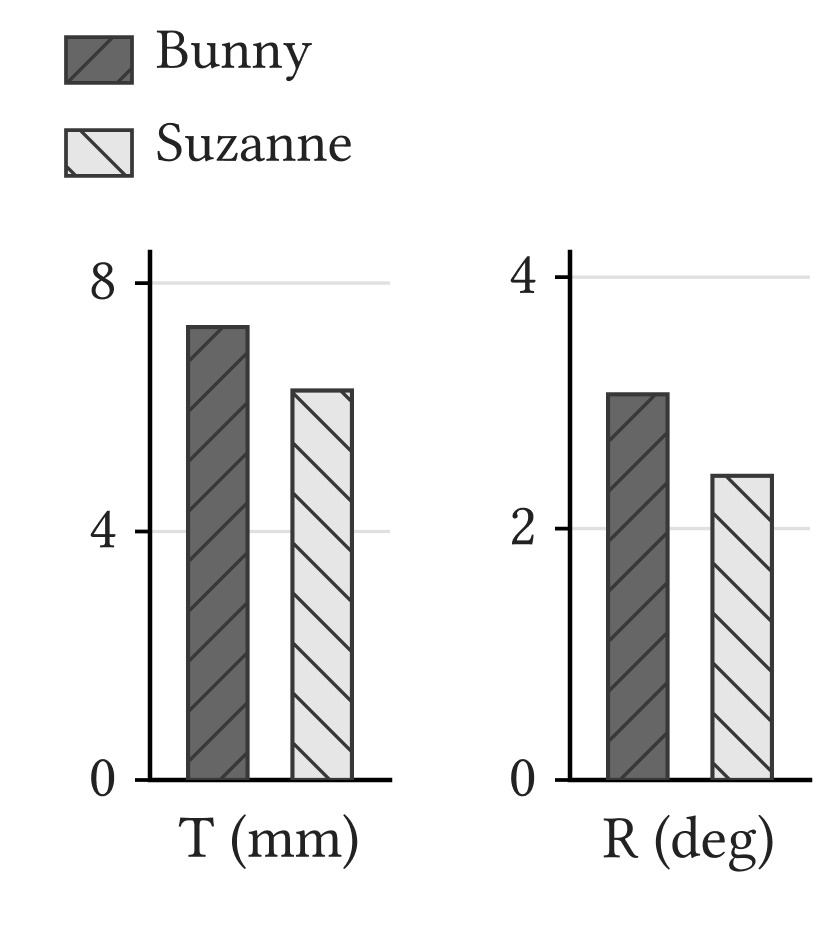}
  \caption{Long sequences (180\,s)}
  \label{fig:accuracy-long-sequences}
\end{subfigure}\hfill
\begin{subfigure}[t]{0.20\textwidth}
  \centering
  \includegraphics[width=\linewidth]{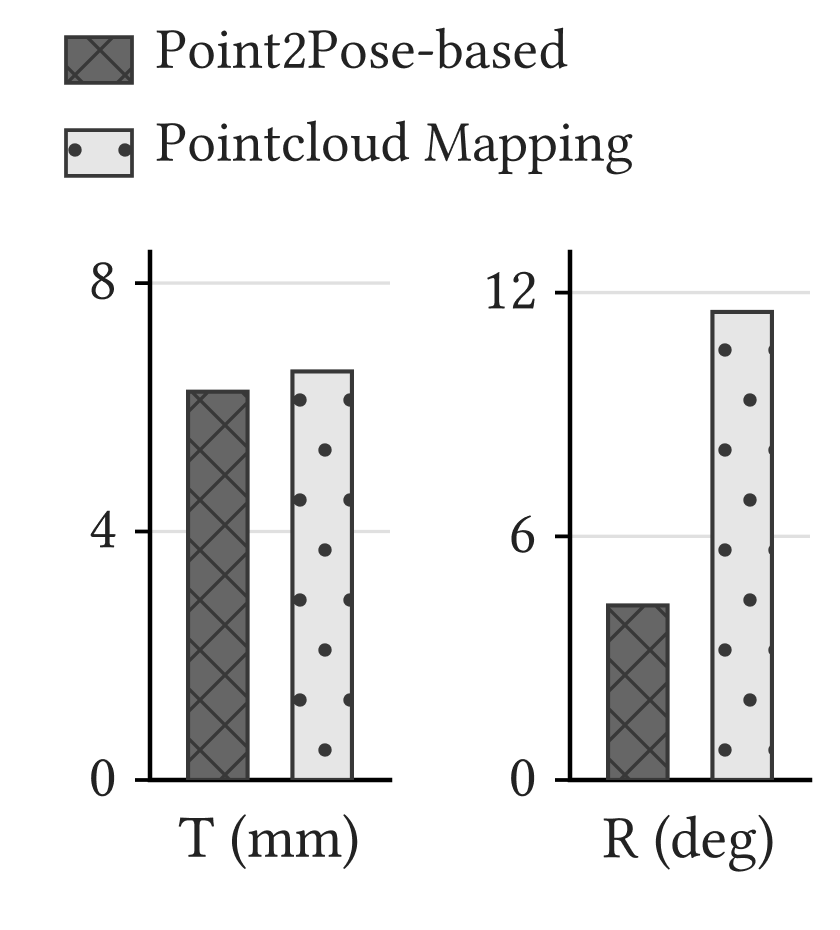}
  \caption{Edge pose estimator}
  \label{fig:accuracy-edge-estimator}
\end{subfigure}
\caption{Pose accuracy across system configurations. \textnormal{(a) Tracking-guided ROI processing improves translation and rotation accuracy over full-image processing. (b) The full setup achieves the best accuracy among the client--edge coordination variants. (c) Tracking over 180\,s maintains accuracy comparable to the corresponding 20\,s runs. (d) Our Point2Pose-based estimator achieves more accurate rotation estimates than Pointcloud Mapping, with similar translation accuracy. (a)–(c) report query-time RMSE, (d) reports source-frame RMSE. T and R denote translation RMSE (mm) and rotation RMSE (degrees).}}
\label{fig:evaluation-pose-accuracy}
\end{figure*}

%% file: tex/figures/evaluation_timing.tex
\begin{figure*}[t]
\centering
\captionsetup{skip=4pt,font+={color=black}}
\captionsetup[subfigure]{position=bottom,font={small,color=black},labelfont=normalfont,justification=centering,skip=1pt}
\begin{subfigure}[t]{0.20\textwidth}
  \centering
  \includegraphics[width=\linewidth]{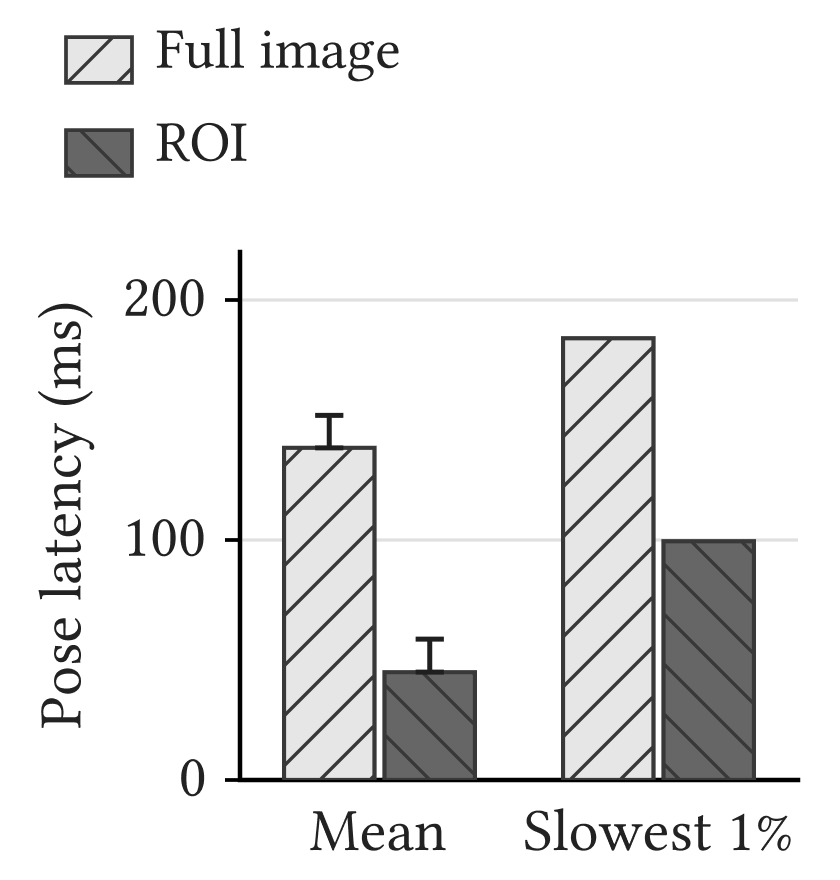}
  \caption{ROI processing}
  \label{fig:timing-roi}
\end{subfigure}\hfill
\begin{subfigure}[t]{0.36\textwidth}
  \centering
  \includegraphics[width=\linewidth]{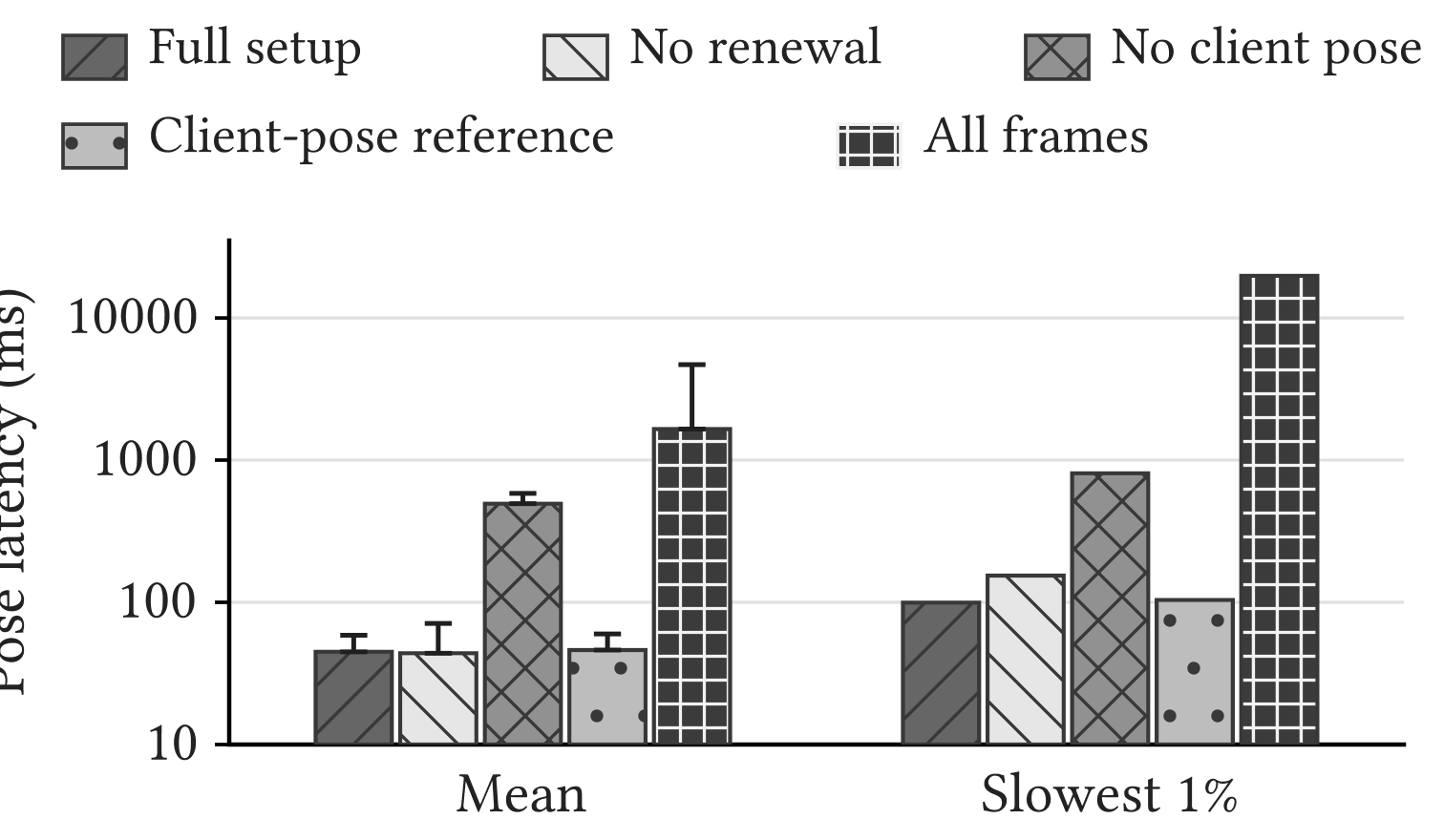}
  \caption{Client--edge coordination}
  \label{fig:timing-coordination}
\end{subfigure}\hfill
\begin{subfigure}[t]{0.20\textwidth}
  \centering
  \includegraphics[width=\linewidth]{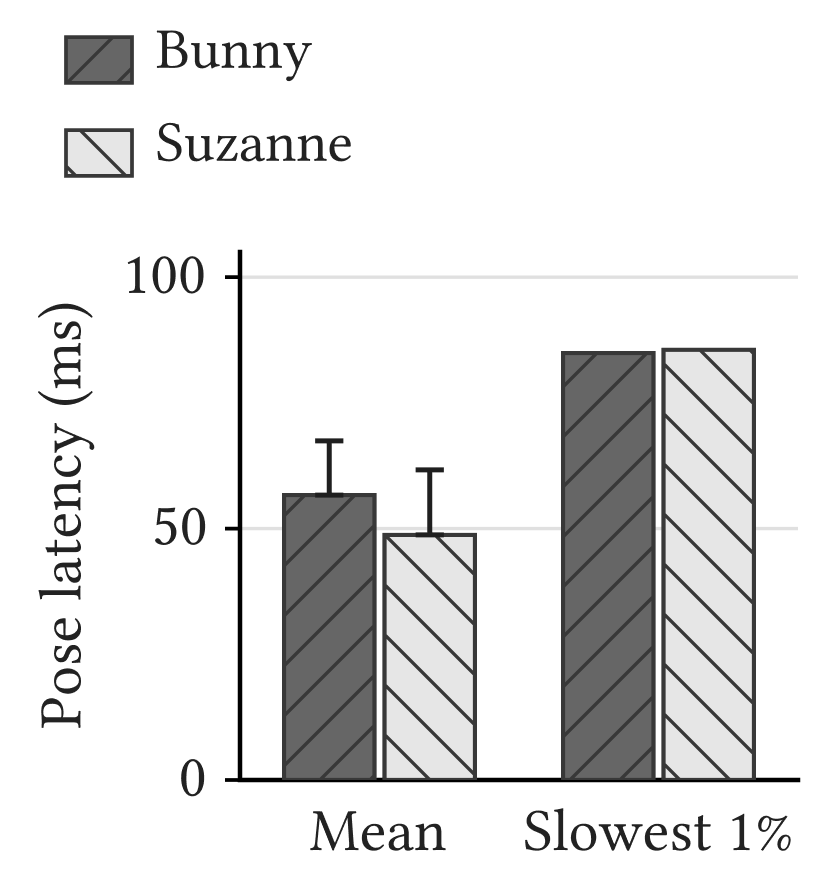}
  \caption{Long sequences (180\,s)}
  \label{fig:timing-long-sequences}
\end{subfigure}\hfill
\begin{subfigure}[t]{0.20\textwidth}
  \centering
  \includegraphics[width=\linewidth]{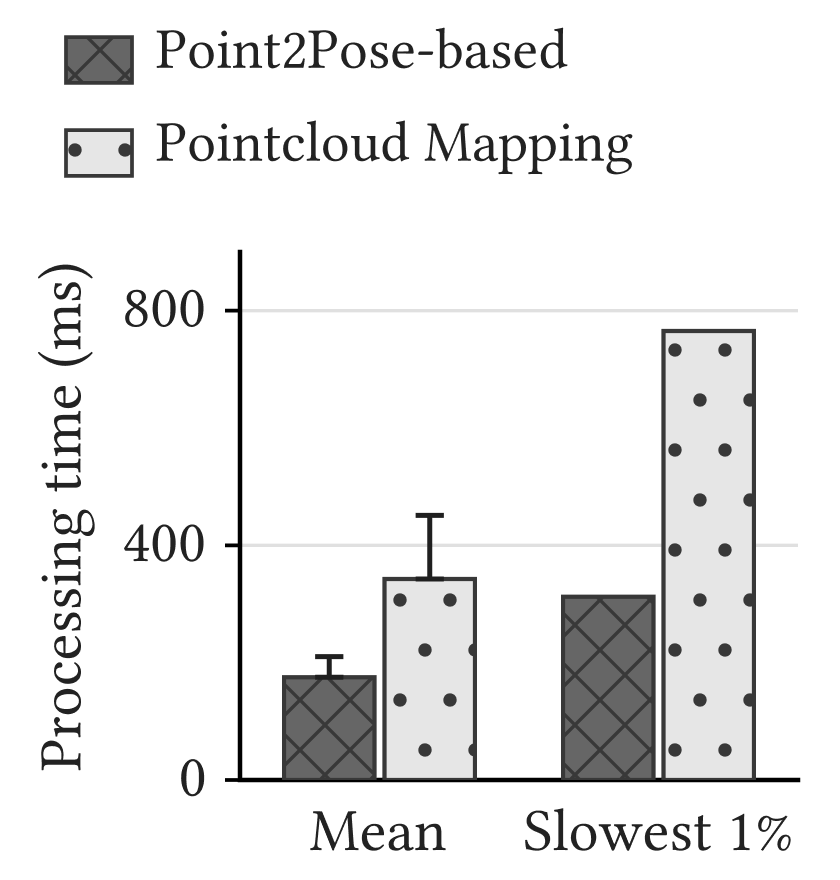}
  \caption{Edge pose estimator}
  \label{fig:timing-edge-estimator}
\end{subfigure}
\caption{Pose latency and edge estimator cost. \textnormal{(a) ROI lowers mean and tail pose latency. (b) Intermediate client poses and latest-frame processing reduce latency. (c) The mean latency of the slowest 1\% of poses is similar for both long sequences. (d) Our Point2Pose-based estimator lowers mean and tail processing time relative to Pointcloud Mapping. Bars compare the overall mean with the mean of the slowest 1\% of samples. Upper whiskers on mean bars show one standard deviation. Panel (b) uses a logarithmic axis.}}
\label{fig:evaluation-timing}
\end{figure*}

%% file: tex/tables/roi_depth_accuracy.tex
\begin{table}[t]
\centering
\captionsetup{font+={color=black}}
\caption{Depth prediction error against ground truth with full-image and ROI-cropped images. \textnormal{Depth estimation errors on full-image and ROI-cropped images calculated against ground-truth depth.}}
\vspace{-1em}
\label{tab:roi-depth-accuracy}
\begingroup\scriptsize
\setlength{\tabcolsep}{3pt}
\begin{tabular*}{\columnwidth}{@{\extracolsep{\fill}}lrr@{}}
\toprule
Metric & Full image & ROI-Cropped Image \\
\midrule
Depth MAE (mm) & 19.84 & 20.17 \\
Depth RMSE (mm) & 216.00 & 216.83 \\
\bottomrule
\end{tabular*}
\vspace{-1em}
\endgroup
\end{table}

%% file: tex/figures/roi_component_costs.tex
\begin{figure}[t]
\centering
\captionsetup{skip=4pt,font+={color=black}}
\captionsetup[subfigure]{position=bottom,font={small,color=black},labelfont=normalfont,justification=centering,skip=1pt}
\includegraphics[width=\linewidth]{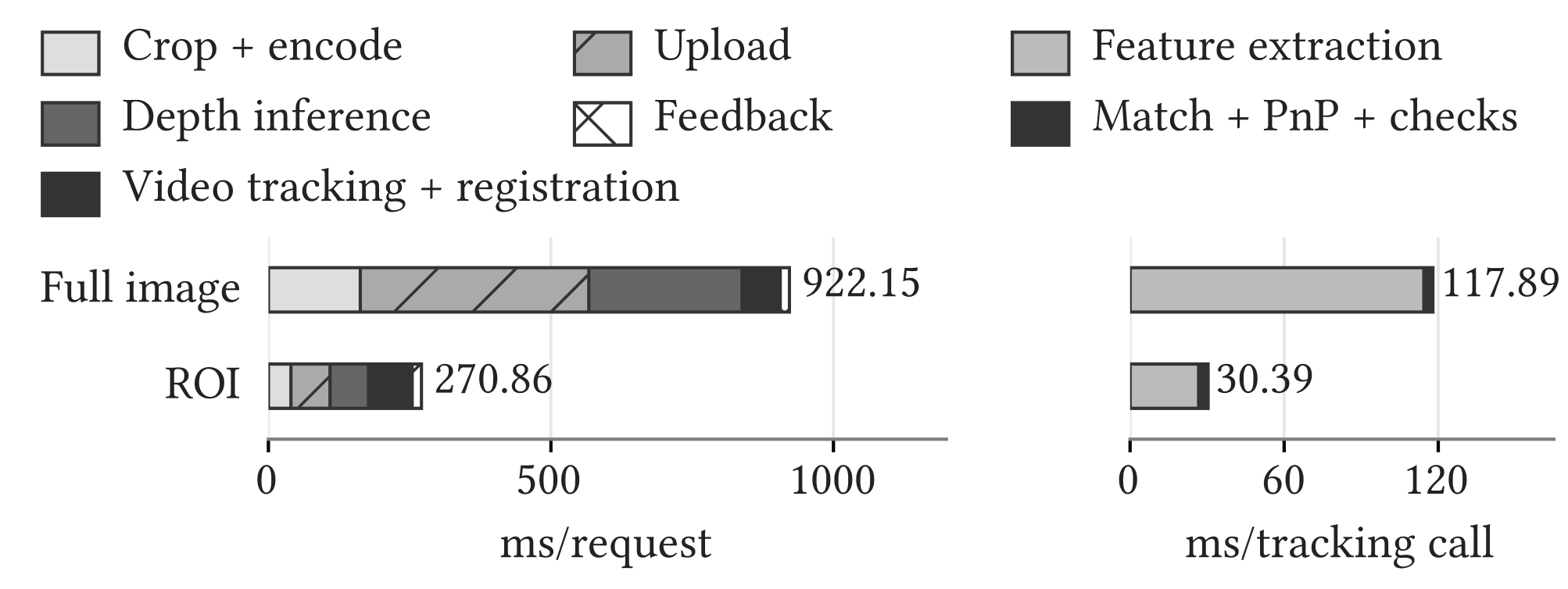}\par
\nointerlineskip
\begin{subfigure}[t]{0.612613\linewidth}
  \centering
  \caption{Reference requests}\label{fig:roi-reference-request-cost}
\end{subfigure}\hfill
\begin{subfigure}[t]{0.369369\linewidth}
  \centering
  \caption{Client tracking}\label{fig:roi-client-tracking-cost}
\end{subfigure}
\caption{Latency breakdown for tracking with ROI-cropped images and full-image. \textnormal{we observe that our ROI cropping significantly reduces system latency in multiple system components.}}
\label{fig:roi-component-time}
\end{figure}

%% file: tex/figures/appendix_edge_gpu.tex
\begin{figure}[t]
\centering
\captionsetup{skip=4pt,font+={color=black}}
\captionsetup[subfigure]{font={small,color=black},labelfont=normalfont,justification=centering,skip=2pt}
\includegraphics[width=\columnwidth]{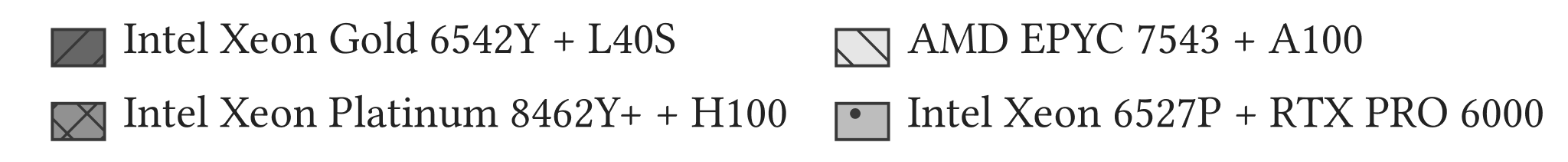}
\begin{subfigure}[t]{0.485\columnwidth}
  \centering
  \includegraphics[width=\linewidth]{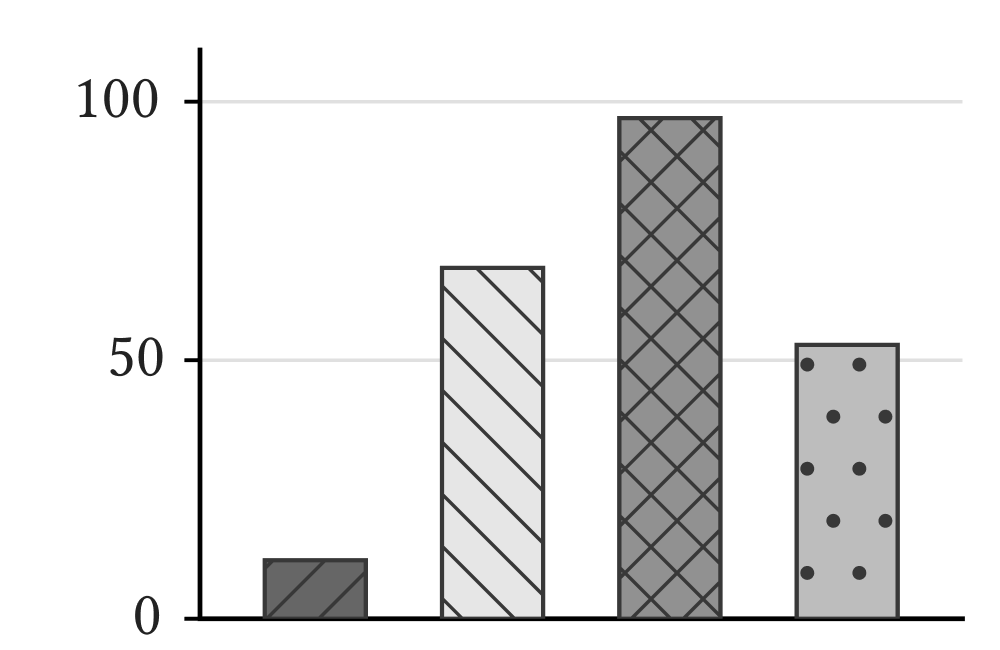}
  \caption{Translation RMSE (mm)}
  \label{fig:accuracy-edge-gpu}
  \label{fig:accuracy-edge-gpu-translation}
\end{subfigure}\hfill
\begin{subfigure}[t]{0.485\columnwidth}
  \centering
  \includegraphics[width=\linewidth]{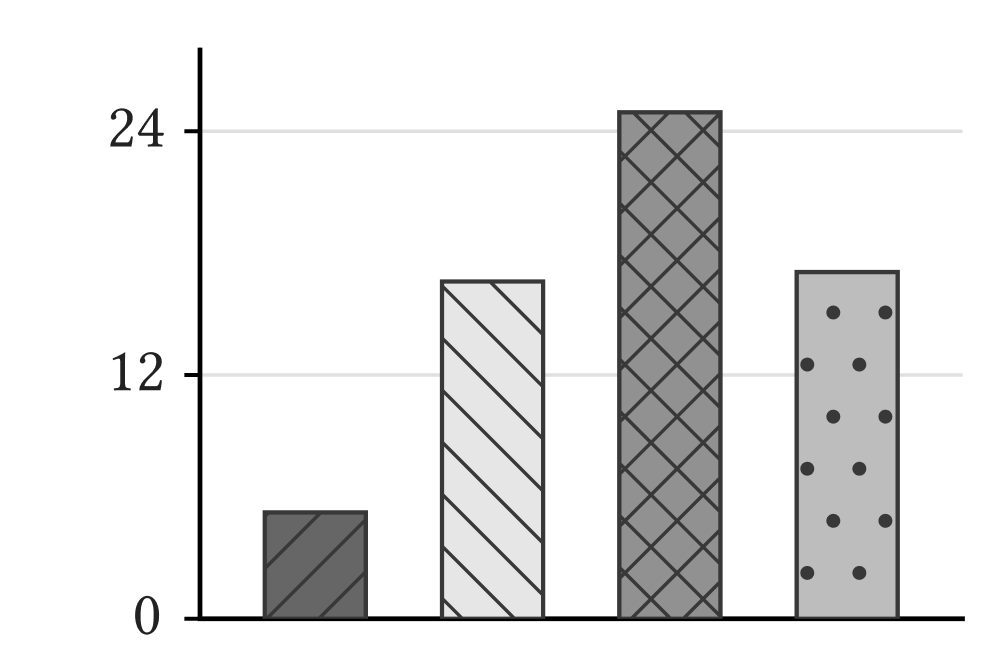}
  \caption{Rotation RMSE (degrees)}
  \label{fig:accuracy-edge-gpu-rotation}
\end{subfigure}
\begin{subfigure}[t]{0.485\columnwidth}
  \centering
  \includegraphics[width=\linewidth]{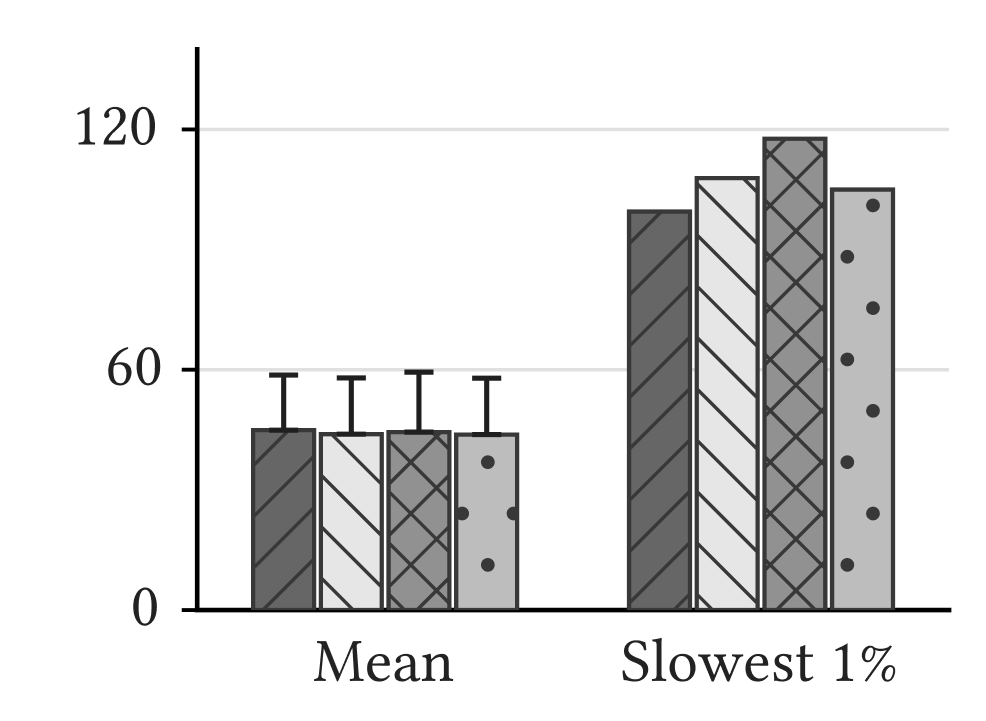}
  \caption{Client pose latency (ms)}
  \label{fig:timing-edge-gpu-latency}
\end{subfigure}\hfill
\begin{subfigure}[t]{0.485\columnwidth}
  \centering
  \includegraphics[width=\linewidth]{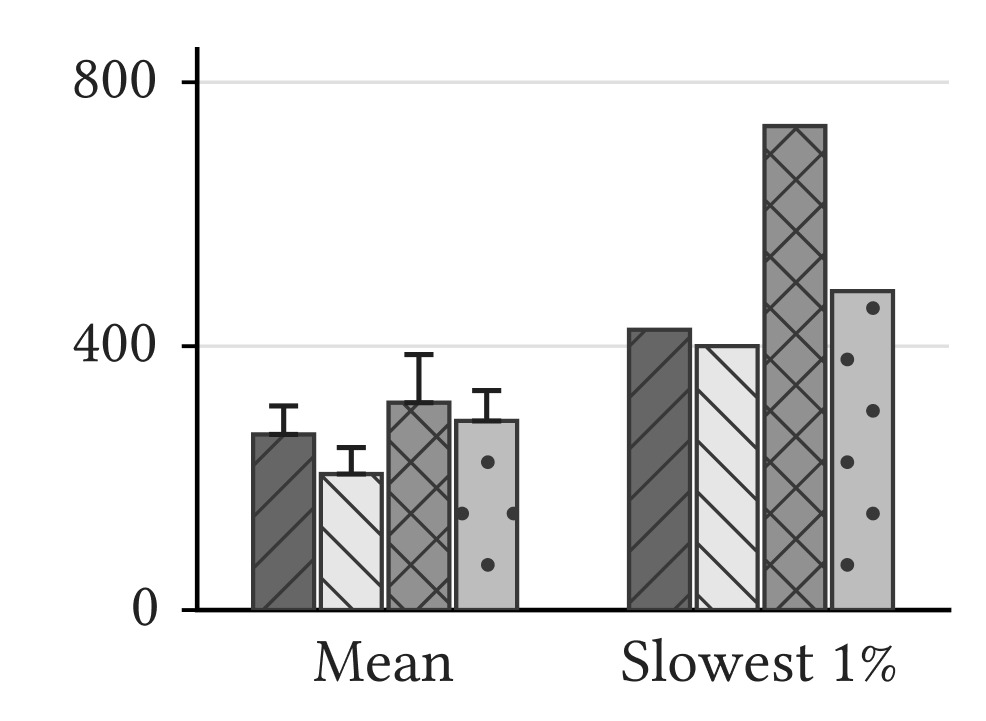}
  \caption{Edge processing time (ms)}
  \label{fig:timing-edge-gpu-processing}
\end{subfigure}
\caption{Tracking accuracy and latency under different edge GPU configurations. \textnormal{
We observe that edge hardware configurations yield different tracking errors despite similar mean client pose latency. (a)–(b) report query-time RMSE.}}
\label{fig:appendix-edge-gpu}
\end{figure}

%% file: tex/related.tex
\section{Related Work}
\label{sec:related}
\label{sec:related-work}

\para{Dynamic Object Anchoring.}
Dynamic anchoring keeps virtual content attached to moving objects. FollowUpAR combines vision with  mmWave radar
measurements~\cite{xu2021followupar}. Pmomo uses depth-based tracking for projection mapping~\cite{zhou2016pmomo}. Qiu et al. estimate metric object poses through monocular visual-inertial fusion~\cite{qiu2018estimating}. Dynamic Anchor~\cite{huang2026dynamicanchor} reconstructs 3D points at keyframes and reuses them for subsequent pose estimates. \sysname extends this tracking approach with proactive reference updates and client-edge coordination.

\para{Object Pose Tracking and Reconstruction.}
Pose trackers obtain object geometry from prior models or online observations. FoundationPose supports either CAD or NeRF models.~\cite{wen2024foundationpose}. OnePose uses object-specific RGB scans~\cite{sun2022onepose}, while MegaPose uses CAD models~\cite{labbe2022megapose}. BundleSDF jointly tracks and reconstructs unknown objects from RGB-D video~\cite{wen2023bundlesdf}. Point2Pose combines video point tracking with depth to build an object map. It estimates poses by registering observed 3D points against this map~\cite{lin2026point2pose}. \sysname adopts this correspondence-and-registration approach to correct the pose of each selected observation. The client uses the corrected pose to place new reference points in object coordinates for subsequent fast-loop estimates.

\para{Depth Inference for Mobile AR.}
Depth inference and completion provide measurements for mobile AR. DepthLab supports depth-based interactions~\cite{du2020depthlab}. InDepth fills gaps in sensed depth~\cite{Zhang2022InDepth}. HybridDepth combines depth from focus with single-image priors~\cite{Ganj2025HybriDepth}. FoundationStereo addresses generalization in learned stereo depth estimation~\cite{wen2025foundationstereo}. Fast FoundationStereo reduces the cost of this inference~\cite{wen2025fastfoundationstereo}. \sysname uses tracking results to crop stereo inputs before depth inference. The client reuses points reconstructed from this depth to estimate poses in subsequent images.

\para{Mobile Visual Processing and Offloading.}
Mobile visual systems combine frequent local updates with expensive inference. Glimpse propagates delayed recognition results through local tracking~\cite{chen2015glimpse}. ARISE coordinates offloading and batching to increase serving capacity under client accuracy requirements~\cite{kong2024arise}. ARIA combines periodic full-frame prediction with fast regional updates on heterogeneous mobile processors~\cite{jung2025aria}. \sysname selects the latest waiting inputs for tracking
and depth inference to limit queuing delay. The client prepares returned 3D points while the edge corrects the corresponding observation's pose. The client checks each candidate reference against a current image before using it for subsequent tracking.

%% file: tex/conclusion.tex
\section{Conclusion}
\label{sec:conclusion}

Through qualitative real-world evaluation and controlled
benchmarks, we demonstrate that our novel fast-slow
tracking design in \sysname enables continuous,
real-time mobile dynamic anchoring without prebuilt
object models.
Our tracking-guided ROI cropping and task coordination
further reduce computation and communication costs,
bringing this design closer to deployment on mobile
devices with different processing and network capabilities.
Future work will extend our real-world evaluation
to longer sequences and more challenging conditions,
including rapid motion and occlusion, to better
understand tracking reliability during extended use.

%% file: tex/acknowledgments.tex
\begin{acks}
This work was supported in part by the U.S. National Science Foundation (NSF)
under Grant Nos. 2236987, 2350189, and 2402383, and by grants from NVIDIA and Lambda.ai.
We thank Worcester Polytechnic Institute's Academic and Research Computing team for providing the Turing computing resources used in this work.
The Turing cluster was initially acquired through NSF MRI Grant DMS-1337943.
We also thank Mr. Zhaoyuan Ma for his assistance in collecting the real-world demonstration data.
\end{acks}

%% file: references.bib
@article{kaufmann2003education,
  author = {Kaufmann, Hannes and Schmalstieg, Dieter},
  title = {Mathematics and geometry education with collaborative augmented reality},
  journal = {Computers \& Graphics},
  volume = {27},
  number = {3},
  pages = {339--345},
  year = {2003},
  doi = {10.1016/S0097-8493(03)00028-1},
  issn = {0097-8493},
  url = {https://doi.org/10.1016/S0097-8493(03)00028-1},
  publisher = {Elsevier BV},
  month = jun
}

@inproceedings{tang2003assembly,
  author = {Tang, Arthur and Owen, Charles and Biocca, Frank and Mou, Weimin},
  title = {Comparative effectiveness of augmented reality in object assembly},
  booktitle = {Proceedings of the SIGCHI Conference on Human Factors in Computing Systems},
  series = {CHI03},
  year = {2003},
  pages = {73--80},
  publisher = {ACM},
  address = {New York, NY, USA},
  doi = {10.1145/642611.642626},
  url = {https://doi.org/10.1145/642611.642626},
  month = apr
}

@inproceedings{gauglitz2014collaboration,
  author = {Gauglitz, Steffen and Nuernberger, Benjamin and Turk, Matthew and H{\"o}llerer, Tobias},
  title = {World-Stabilized Annotations and Virtual Scene Navigation for Remote Collaboration},
  booktitle = {Proceedings of the 27th Annual ACM Symposium on User Interface Software and Technology},
  series = {UIST '14},
  year = {2014},
  pages = {449--459},
  publisher = {Association for Computing Machinery},
  address = {New York, NY, USA},
  doi = {10.1145/2642918.2647372}
}

@inproceedings{zhao2021xihe,
  author = {Zhao, Yiqin and Guo, Tian},
  title = {Xihe: a 3D vision-based lighting estimation framework for mobile augmented reality},
  booktitle = {Proceedings of the 19th Annual International Conference on Mobile Systems, Applications, and Services},
  series = {MobiSys '21},
  year = {2021},
  pages = {28--40},
  publisher = {ACM},
  address = {New York, NY, USA},
  doi = {10.1145/3458864.3467886},
  url = {https://doi.org/10.1145/3458864.3467886},
  month = jun
}

@inproceedings{lin2026point2pose,
  title = {{Point2Pose}: Occlusion-Recovering {6D} Pose Tracking and {3D} Reconstruction for Multiple Unknown Objects via {2D} Point Trackers},
  author = {Lin, Tzu-Yuan and Lee, Ho Jae and Doherty, Kevin and Lee, Yonghyeon and Kim, Sangbae},
  booktitle = {Computer Vision -- ECCV 2026},
  series = {Lecture Notes in Computer Science},
  volume = {17059},
  year = {2026},
  pages = {442--459},
  publisher = {Springer Nature Switzerland},
  address = {Cham},
  doi = {10.1007/978-3-032-37086-0_24},
  editor = {Favaro, Paolo and Kukelova, Zuzana and Maki, Atsuto and Rohrbach, Anna and Schindler, Konrad and Tombari, Federico},
  isbn = {978-3-032-37086-0}
}

@inproceedings{chen2015glimpse,
  author = {Chen, Tiffany Yu-Han and Ravindranath, Lenin and Deng, Shuo and Bahl, Paramvir and Balakrishnan, Hari},
  title = {{Glimpse}: Continuous, Real-Time Object Recognition on Mobile Devices},
  booktitle = {Proceedings of the 13th ACM Conference on Embedded Networked Sensor Systems},
  series = {SenSys '15},
  year = {2015},
  publisher = {ACM},
  address = {New York, NY, USA},
  pages = {155--168},
  doi = {10.1145/2809695.2809711},
  url = {https://doi.org/10.1145/2809695.2809711},
  month = nov
}

@inproceedings{kong2024arise,
  author = {Kong, Z. Jonny and Xu, Qiang and Hu, Y. Charlie},
  title = {{ARISE}: High-Capacity {AR} Offloading Inference Serving via Proactive Scheduling},
  booktitle = {Proceedings of the 22nd Annual International Conference on Mobile Systems, Applications and Services},
  series = {MOBISYS '24},
  year = {2024},
  publisher = {ACM},
  address = {New York, NY, USA},
  pages = {451--464},
  doi = {10.1145/3643832.3661894},
  url = {https://doi.org/10.1145/3643832.3661894},
  month = jun
}

@misc{google2023arcore,
  title = {ARCore},
  author = {{Google}},
  year = {2026},
  howpublished = {Google for Developers Documentation},
  url = {https://developers.google.com/ar},
  urldate = {2026-12-04},
  note = {Accessed: 2026-12-04}
}

@inproceedings{jung2025aria,
author = {Jung, Chanyoung and Lee, Jeho and Kim, Gunjoong and Kim, Jiwon and Park, Seonghoon and Cha, Hojung},
title = {ARIA: Optimizing Vision Foundation Model Inference on Heterogeneous Mobile Processors for Augmented Reality},
year = {2025},
isbn = {9798400714535},
publisher = {ACM},
address = {New York, NY, USA},
url = {https://doi.org/10.1145/3711875.3729161},
doi = {10.1145/3711875.3729161},
booktitle = {Proceedings of the 23rd Annual International Conference on Mobile Systems, Applications and Services},
pages = {249–262},
numpages = {14},
location = {Hilton Anaheim, Anaheim, CA, USA},
series = {MobiSys '25},
  month = jun
}

@inproceedings{labbe2022megapose,
    title     = {MegaPose: 6D Pose Estimation of Novel Objects via Render \& Compare},
    author    = {Labb\'e, Yann and Manuelli, Lucas and Mousavian, Arsalan and Tyree, Stephen and Birchfield, Stan and Tremblay, Jonathan and Carpentier, Justin and Aubry, Mathieu and Fox, Dieter and Sivic, Josef},
    booktitle = {Proceedings of The 6th Conference on Robot Learning},
    year      = {2023},
    pages     = {715--725},
    volume    = {205},
    series    = {Proceedings of Machine Learning Research},
    publisher = {PMLR},
    url       = {https://proceedings.mlr.press/v205/labbe23a.html},
  editor = {Liu, Karen and Kulic, Dana and Ichnowski, Jeff},
  month = {14--18 Dec}
}

@INPROCEEDINGS {wen2024foundationpose,
author = { Wen, Bowen and Yang, Wei and Kautz, Jan and Birchfield, Stan },
booktitle = {Proceedings of the IEEE/CVF Conference on Computer Vision and Pattern Recognition (CVPR)},
title = {{FoundationPose: Unified 6D Pose Estimation and Tracking of Novel Objects}},
year = {2024},
volume = {},
ISSN = {},
pages = {17868-17879},
doi = {10.1109/CVPR52733.2024.01692},
url = {https://doi.ieeecomputersociety.org/10.1109/CVPR52733.2024.01692},
publisher = {IEEE Computer Society},
address = {Los Alamitos, CA, USA},
month =Jun
}

@INPROCEEDINGS{wen2023bundlesdf,
  author={Wen, Bowen and Tremblay, Jonathan and Blukis, Valts and Tyree, Stephen and Müller, Thomas and Evans, Alex and Fox, Dieter and Kautz, Jan and Birchfield, Stan},
  booktitle={Proceedings of the IEEE/CVF Conference on Computer Vision and Pattern Recognition (CVPR)},
  title={BundleSDF: Neural 6-DoF Tracking and 3D Reconstruction of Unknown Objects},
  year={2023},
  publisher={IEEE},
  volume={},
  number={},
  pages={606-617},
  doi={10.1109/CVPR52729.2023.00066},
  month = jun
}

@inproceedings{wen2025fastfoundationstereo,
  title = {{Fast-FoundationStereo}: Real-Time Zero-Shot Stereo Matching},
  author = {Wen, Bowen and Dewan, Shaurya and Birchfield, Stan},
  booktitle = {Proceedings of the IEEE/CVF Conference on Computer Vision and Pattern Recognition (CVPR)},
  year = {2026},
  pages = {7513--7524},
  publisher = {IEEE},
  url = {https://openaccess.thecvf.com/content/CVPR2026/html/Wen_Fast-FoundationStereo_Real-Time_Zero-Shot_Stereo_Matching_CVPR_2026_paper.html},
  month = jun
}

@INPROCEEDINGS{wen2025foundationstereo,
  author={Wen, Bowen and Trepte, Matthew and Aribido, Joseph and Kautz, Jan and Gallo, Orazio and Birchfield, Stan},
  booktitle={Proceedings of the IEEE/CVF Conference on Computer Vision and Pattern Recognition (CVPR)},
  title={FoundationStereo: Zero-Shot Stereo Matching},
  year={2025},
  publisher={IEEE},
  volume={},
  number={},
  pages={5249-5260},
  doi={10.1109/CVPR52734.2025.00495},
  month = jun
}

@inproceedings{xu2021followupar,
author = {Xu, Jingao and Chi, Guoxuan and Yang, Zheng and Li, Danyang and Zhang, Qian and Ma, Qiang and Miao, Xin},
title = {FollowUpAR: enabling follow-up effects in mobile AR applications},
year = {2021},
isbn = {9781450384438},
publisher = {ACM},
address = {New York, NY, USA},
url = {https://doi.org/10.1145/3458864.3467675},
doi = {10.1145/3458864.3467675},
booktitle = {Proceedings of the 19th Annual International Conference on Mobile Systems, Applications, and Services},
pages = {1–13},
numpages = {13},
location = {Virtual Event, Wisconsin},
series = {MobiSys '21},
  month = jun
}

@inproceedings{du2020depthlab,
author = {Du, Ruofei and Turner, Eric and Dzitsiuk, Maksym and Prasso, Luca and Duarte, Ivo and Dourgarian, Jason and Afonso, Joao and Pascoal, Jose and Gladstone, Josh and Cruces, Nuno and Izadi, Shahram and Kowdle, Adarsh and Tsotsos, Konstantine and Kim, David},
title = {DepthLab: Real-time 3D Interaction with Depth Maps for Mobile Augmented Reality},
year = {2020},
isbn = {9781450375146},
publisher = {ACM},
address = {New York, NY, USA},
url = {https://doi.org/10.1145/3379337.3415881},
doi = {10.1145/3379337.3415881},
booktitle = {Proceedings of the 33rd Annual ACM Symposium on User Interface Software and Technology},
pages = {829–843},
numpages = {15},
location = {Virtual Event, USA},
series = {UIST '20},
  month = oct
}

@INPROCEEDINGS{sun2022onepose,
  author={Sun, Jiaming and Wang, Zihao and Zhang, Siyu and He, Xingyi and Zhao, Hongcheng and Zhang, Guofeng and Zhou, Xiaowei},
  booktitle={2022 IEEE/CVF Conference on Computer Vision and Pattern Recognition (CVPR)}, 
  title={OnePose: One-Shot Object Pose Estimation without CAD Models}, 
  year={2022},
  publisher={IEEE},
  volume={},
  number={},
  pages={6815-6824},
  doi={10.1109/CVPR52688.2022.00670}}

@inproceedings{zhou2016pmomo,
author = {Zhou, Yi and Xiao, Shuangjiu and Tang, Ning and Wei, Zhiyong and Chen, Xu},
title = {Pmomo: Projection Mapping on Movable 3D Object},
year = {2016},
isbn = {9781450333627},
publisher = {ACM},
address = {New York, NY, USA},
url = {https://doi.org/10.1145/2858036.2858329},
doi = {10.1145/2858036.2858329},
booktitle = {Proceedings of the 2016 CHI Conference on Human Factors in Computing Systems},
pages = {781–790},
numpages = {10},
location = {San Jose, California, USA},
series = {CHI'16},
  month = may
}

@INPROCEEDINGS{qiu2018estimating,
  author={Qiu, Kejie and Qin, Tong and Xie, Hongwen and Shen, Shaojie},
  booktitle={2018 IEEE/RSJ International Conference on Intelligent Robots and Systems (IROS)},
  title={Estimating Metric Poses of Dynamic Objects Using Monocular Visual-Inertial Fusion},
  year={2018},
  publisher={IEEE},
  volume={},
  number={},
  pages={62-68},
  doi={10.1109/IROS.2018.8593748},
  url = {https://doi.org/10.1109/IROS.2018.8593748},
  month = oct
}

@article{fischler1981random,
author = {Fischler, Martin A. and Bolles, Robert C.},
title = {Random sample consensus: a paradigm for model fitting with applications to image analysis and automated cartography},
year = {1981},
issue_date = {June 1981},
publisher = {Association for Computing Machinery (ACM)},
address = {New York, NY, USA},
volume = {24},
number = {6},
issn = {1557-7317},
url = {https://doi.org/10.1145/358669.358692},
doi = {10.1145/358669.358692},
journal = {Communications of the ACM},
month = jun,
pages = {381–395},
numpages = {15}
}

@inproceedings{turk1994zippered,
author = {Turk, Greg and Levoy, Marc},
title = {Zippered polygon meshes from range images},
year = {1994},
isbn = {0897916670},
publisher = {ACM Press},
address = {New York, NY, USA},
url = {https://doi.org/10.1145/192161.192241},
doi = {10.1145/192161.192241},
booktitle = {Proceedings of the 21st annual conference on Computer graphics and interactive techniques},
pages = {311–318},
numpages = {8},
series = {SIGGRAPH '94}
}

@misc{blender_software,
  author       = {{Blender Online Community}},
  title        = {{Blender 5.0}},
  year         = {2025},
  howpublished = {Computer software},
  url          = {https://www.blender.org/releases/5-0/},
  note         = {Software version 5.0.1. Accessed: 2026-12-04},
  urldate = {2026-12-04}
}

@misc{blender_suzanne,
  author       = {{Blender Foundation}},
  title        = {{Mesh Primitives - Blender 5.0 Manual}},
  year         = {2025},
  url          = {https://docs.blender.org/manual/en/5.0/modeling/meshes/primitives.html#monkey},
  note         = {Monkey (Suzanne) section. Accessed: 2026-12-04},
  urldate = {2026-12-04}
}

@INPROCEEDINGS{Ganj2025HybriDepth,
  title     = "{HybridDepth: Robust Metric Depth Fusion by Leveraging Depth from
               Focus and Single-Image Priors}",
  author    = "Ganj, Ashkan and Su, Hang and Guo, Tian",
  booktitle = {Proceedings of the Winter Conference on Applications of Computer Vision (WACV)},
  pages     = "973--982",
  year      =  2025,
  publisher = {IEEE},
  doi       = "10.1109/WACV61041.2025.00104",
  month = feb
}

@ARTICLE{Zhang2022InDepth,
  title     = "{InDepth: Real-time Depth Inpainting for Mobile Augmented
               Reality}",
  author    = "Zhang, Yunfan and Scargill, Tim and Vaishnav, Ashutosh and
               Premsankar, Gopika and Di Francesco, Mario and Gorlatova, Maria",
  journal   = {Proceedings of the ACM on Interactive, Mobile, Wearable and Ubiquitous Technologies},
  publisher = {Association for Computing Machinery (ACM)},
  address   = "New York, NY, USA",
  volume    =  6,
  number    =  1,
  pages     = "1--25",
  month     =  mar,
  year      =  2022,
  doi       = "10.1145/3517260",
  issn = {2474-9567},
  url = {https://doi.org/10.1145/3517260},
  day = {29}
}

@inproceedings{rublee2011orb,
  author    = {Rublee, Ethan and Rabaud, Vincent and Konolige, Kurt and Bradski, Gary},
  title     = {ORB: An efficient alternative to SIFT or SURF},
  booktitle = {2011 International Conference on Computer Vision},
  year      = {2011},
  pages     = {2564--2571},
  publisher = {IEEE},
  address   = {Barcelona, Spain},
  doi       = {10.1109/ICCV.2011.6126544},
  url = {https://doi.org/10.1109/ICCV.2011.6126544},
  month = nov
}

@article{zhao2022alike,
  author  = {Zhao, Xiaoming and Wu, Xingming and Miao, Jinyu and Chen, Weihai and Chen, Peter C. Y. and Li, Zhengguo},
  title   = {{ALIKE}: Accurate and Lightweight Keypoint Detection and Descriptor Extraction},
  journal = {IEEE Transactions on Multimedia},
  year    = {2023},
  volume  = {25},
  pages   = {3101--3112},
  doi     = {10.1109/TMM.2022.3155927},
  issn = {1941-0077},
  url = {https://doi.org/10.1109/TMM.2022.3155927},
  publisher = {Institute of Electrical and Electronics Engineers (IEEE)}
}

@inproceedings{segal2009gicp,
  author    = {A. Segal and D. Haehnel and S. Thrun},
  title     = {{Generalized-ICP}},
  booktitle = {Proceedings of Robotics: Science and Systems},
  year      = {2009},
  numpages  = {8},
  month     = jun,
  address   = {Seattle, USA},
  publisher = {Robotics: Science and Systems Foundation},
  doi       = {10.15607/RSS.2009.V.021}
}

@misc{ungureanu2020hololens,
  author = {Dorin Ungureanu and Federica Bogo and Silvano Galliani and Pooja Sama and Xin Duan and Casey Meekhof and Jan Stühmer and Thomas J. Cashman and Bugra Tekin and Johannes L. Schönberger and Pawel Olszta and Marc Pollefeys},
  title = {{HoloLens 2 Research Mode as a Tool for Computer Vision Research}},
  year = {2020},
  eprint = {2008.11239},
  archivePrefix = {arXiv},
  doi = {10.48550/arXiv.2008.11239},
  url = {https://arxiv.org/abs/2008.11239},
  primaryclass = {cs.CV}
}

@inproceedings{doersch2023tapir,
  author = {Doersch, Carl and Yang, Yi and Vecerik, Mel and Gokay, Dilara and Gupta, Ankush and Aytar, Yusuf and Carreira, Joao and Zisserman, Andrew},
  title = {TAPIR: Tracking Any Point with Per-Frame Initialization and Temporal Refinement},
  booktitle = {Proceedings of the IEEE/CVF International Conference on Computer Vision (ICCV)},
  year = {2023},
  pages = {10061--10072},
  publisher = {IEEE},
  month = oct,
  url = {https://openaccess.thecvf.com/content/ICCV2023/html/Doersch_TAPIR_Tracking_Any_Point_with_Per-Frame_Initialization_and_Temporal_Refinement_ICCV_2023_paper.html}
}

@inproceedings{bopdatasets,
  author = {Hoda{\v n}, Tom{\'a}{\v s} and Michel, Frank and Brachmann, Eric and Kehl, Wadim and Buch, Anders Glent and Kraft, Dirk and Drost, Bertram and Vidal, Joel and Ihrke, Stephan and Zabulis, Xenophon and Sahin, Caner and Manhardt, Fabian and Tombari, Federico and Kim, Tae-Kyun and Matas, Ji{\v r}{\'i} and Rother, Carsten},
  title = {{BOP}: Benchmark for {6D} Object Pose Estimation},
  booktitle = {Computer Vision -- ECCV 2018},
  series = {Lecture Notes in Computer Science},
  volume = {11214},
  year = {2018},
  pages = {19--35},
  publisher = {Springer International Publishing},
  address = {Cham},
  doi = {10.1007/978-3-030-01249-6_2}
}

@inproceedings{brachmann2014objectcoordinates,
  author = {Brachmann, Eric and Krull, Alexander and Michel, Frank and Gumhold, Stefan and Shotton, Jamie and Rother, Carsten},
  title = {Learning {6D} Object Pose Estimation Using {3D} Object Coordinates},
  booktitle = {Computer Vision -- ECCV 2014},
  series = {Lecture Notes in Computer Science},
  volume = {8690},
  year = {2014},
  pages = {536--551},
  publisher = {Springer International Publishing},
  address = {Cham},
  doi = {10.1007/978-3-319-10605-2_35},
  editor = {Fleet, David and Pajdla, Tomas and Schiele, Bernt and Tuytelaars, Tinne},
  isbn = {978-3-319-10605-2}
}

@incollection{riley2010ns3,
  author = {Riley, George F. and Henderson, Thomas R.},
  title = {The {ns-3} Network Simulator},
  booktitle = {Modeling and Tools for Network Simulation},
  editor = {Wehrle, Klaus and G{\"u}ne{\c s}, Mesut and Gross, James},
  year = {2010},
  pages = {15--34},
  publisher = {Springer Berlin Heidelberg},
  address = {Berlin, Heidelberg},
  doi = {10.1007/978-3-642-12331-3_2},
  isbn = {978-3-642-12331-3},
  url = {https://doi.org/10.1007/978-3-642-12331-3_2}
}

@article{lowe2004sift,
  author = {Lowe, David G.},
  title = {Distinctive Image Features from Scale-Invariant Keypoints},
  journal = {International Journal of Computer Vision},
  year = {2004},
  volume = {60},
  number = {2},
  pages = {91--110},
  doi = {10.1023/B:VISI.0000029664.99615.94},
  month = nov,
  day = {01},
  issn = {1573-1405},
  url = {https://doi.org/10.1023/B:VISI.0000029664.99615.94}
}

@inproceedings{potje2024xfeat,
  author = {Potje, Guilherme and Cadar, Felipe and Araujo, Andr\'e and Martins, Renato and Nascimento, Erickson R.},
  title = {{XFeat}: Accelerated Features for Lightweight Image Matching},
  booktitle = {Proceedings of the IEEE/CVF Conference on Computer Vision and Pattern Recognition (CVPR)},
  year = {2024},
  pages = {2682--2691},
  publisher = {IEEE},
  doi = {10.1109/CVPR52733.2024.00259},
  url = {https://openaccess.thecvf.com/content/CVPR2024/html/Potje_XFeat_Accelerated_Features_for_Lightweight_Image_Matching_CVPR_2024_paper.html},
  month = jun
}

@article{zhao2023aliked,
  author = {Zhao, Xiaoming and Wu, Xingming and Chen, Weihai and Chen, Peter C. Y. and Xu, Qingsong and Li, Zhengguo},
  title = {{ALIKED}: A Lighter Keypoint and Descriptor Extraction Network via Deformable Transformation},
  journal = {IEEE Transactions on Instrumentation and Measurement},
  year = {2023},
  volume = {72},
  pages = {1--16},
  doi = {10.1109/TIM.2023.3271000},
  issn = {1557-9662},
  url = {https://doi.org/10.1109/TIM.2023.3271000},
  publisher = {Institute of Electrical and Electronics Engineers (IEEE)}
}

@inproceedings{detone2018superpoint,
  author = {DeTone, Daniel and Malisiewicz, Tomasz and Rabinovich, Andrew},
  title = {{SuperPoint}: Self-Supervised Interest Point Detection and Description},
  booktitle = {Proceedings of the IEEE Conference on Computer Vision and Pattern Recognition (CVPR) Workshops},
  year = {2018},
  numpages = {13},
  publisher = {IEEE},
  doi = {10.1109/CVPRW.2018.00060},
  url = {https://openaccess.thecvf.com/content_cvpr_2018_workshops/w9/html/DeTone_SuperPoint_Self-Supervised_Interest_CVPR_2018_paper.html},
  month = jun
}

@inproceedings{huang2026dynamicanchor,
  author = {Huang, Zhanhong and Zhao, Yiqin and Guo, Tian},
  title = {An Empirical Study of Depth Inference Scheduling for Dynamic Anchoring in Mobile {AR}},
  booktitle = {Proceedings of the 4th ACM Workshop on Mobile Immersive Computing, Networking, and Systems},
  series = {ImmerCom '26},
  year = {2026},
  pages = {107--114},
  publisher = {ACM},
  address = {New York, NY, USA},
  doi = {10.1145/3842656.3843833},
  url = {https://doi.org/10.1145/3842656.3843833},
  month = oct
}

@inproceedings{ravi2024sam2,
  title={{SAM 2}: Segment Anything in Images and Videos},
  author={Ravi, Nikhila and Gabeur, Valentin and Hu, Yuan-Ting and Hu, Ronghang and Ryali, Chaitanya and Ma, Tengyu and Khedr, Haitham and R\"{a}dle, Roman and Rolland, Chloe and Gustafson, Laura and Mintun, Eric and Pan, Junting and Alwala, Kalyan Vasudev and Carion, Nicolas and Wu, Chao-Yuan and Girshick, Ross and Dollar, Piotr and Feichtenhofer, Christoph},
  booktitle={International Conference on Learning Representations},
  year={2025},
  volume={2025},
  pages={28085--28128},
  url={https://proceedings.iclr.cc/paper_files/paper/2025/file/45c1f6a8cbf2da59ebf2c802b4f742cd-Paper-Conference.pdf},
  editor = {Y. Yue and A. Garg and N. Peng and F. Sha and R. Yu}
}

@misc{xrealbeampro,
  author = {{XREAL}},
  title = {{XREAL Beam Pro | All Your Apps in AR}},
  year = {2024},
  url = {https://www.xreal.com/us/beampro},
  note = {Accessed: 2026-12-04},
  urldate = {2026-12-04}
}

@misc{lego2025volvol120,
  author = {{The LEGO Group}},
  title = {{Volvo L120 Electric Wheel Loader}},
  year = {2025},
  howpublished = {Building instructions for {LEGO Technic} set 42209},
  url = {https://www.lego.com/en-us/service/building-instructions/42209},
  note = {Accessed: 2026-12-04},
  urldate = {2026-12-04}
}
